\documentclass{article}
\usepackage{iclr2027_conference,times}
\iclrfinalcopy

\usepackage{amsmath,amsfonts,bm}

\def\eqref#1{equation~\ref{#1}}

\def\1{\bm{1}}

\DeclareMathAlphabet{\mathsfit}{\encodingdefault}{\sfdefault}{m}{sl}
\SetMathAlphabet{\mathsfit}{bold}{\encodingdefault}{\sfdefault}{bx}{n}

\definecolor{mycitecolor}{RGB}{0,0,153}  %
\usepackage[colorlinks=true,
            citecolor=mycitecolor,   %
            linkcolor=black,         %
            urlcolor=black]          %
           {hyperref}
\usepackage{pifont}           

\usepackage{url}
\usepackage{graphicx}
\usepackage{rotating}   %
\usepackage{booktabs}
\usepackage{multirow}
\usepackage{amsmath,amssymb}
\usepackage{enumitem}
\usepackage[table]{xcolor}

\definecolor{bestcolor}{RGB}{0,82,224}
\newcommand{\best}[1]{\textcolor{bestcolor}{\textbf{#1}}}  %
\definecolor{gbestcolor}{RGB}{200,30,30}
\newsavebox{\gbestbox}
\newcommand{\gbest}[1]{{\sbox{\gbestbox}{#1}\usebox{\gbestbox}\kern-\wd\gbestbox
  \raisebox{-2.2pt}[0pt][0pt]{\textcolor{gbestcolor}{\rule{\wd\gbestbox}{0.6pt}}}}}
\definecolor{ourrow}{RGB}{226,238,252}
\newcommand{\ours}{\rowcolor{ourrow}}   %

\newcommand{\sg}{\mathrm{sg}}          %
\newcommand{\bemb}{\mathbf{b}}         %
\newcommand{\ctok}{\mathbf{h}}         %
\newcommand{\lvin}{\mathbf{u}}          %
\newcommand{\loss}[1]{\mathcal{L}_{\text{#1}}}

\title{A Physiology-Aware Hierarchical Foundation Model for Long-Context Waveform Representation Learning}

\author{Minxiao Wang$^{1}$, Xiaoda Wang$^{1}$, Zhaoliang Chen$^{1}$, Md Sanzid Bin Hossain$^{1}$, \\
\textbf{Saurabh Kataria$^{2}$, Xintong Li$^{1}$, Matthew T Clark$^{3}$, Timothy Ruchti$^{3}$, Tony C Pan$^{1}$,} \\
\textbf{Joo Heung Yoon$^{4}$, Carl Yang$^{1}$, Ran Xiao$^{1}$, Runze Yan$^{1}$, Gilles Clermont$^{5}$, Xiao Hu$^{1}$} \\[4pt]
\small $^{1}$Emory University \quad $^{2}$Indian Institute of Technology Madras \quad $^{3}$Nihon Kohden Digital Health Solutions \\
\small $^{4}$University of Pittsburgh Medical Center \quad $^{5}$University of Pittsburgh
}

\begin{document}
\maketitle

\begin{abstract}
Photoplethysmography (PPG) contains information at multiple timescales, from morphology within a cardiac cycle to changes across beats, minutes, and hours.
Most existing PPG foundation models, however, divide signals into fixed-length patches and encode short windows of seconds to minutes independently.
Consequently, their representation units may cut across meaningful cardiac structures, and their encoders cannot carry information from one window to the next.
We introduce Physio-HNet, a causal hierarchical encoder that addresses both limitations and extends the context of PPG representation learning from seconds to hours.
Waveform landmarks and cardiac-cycle structure guide variable-length sub-beat and beat-level chunking, replacing fixed-length patches with physiologically informed units.
Hierarchical compression yields one embedding per cardiac cycle, and recurrent state carries these embeddings through hours of recording.
Following self-supervised pretraining, continued pretraining uses routinely measured vital signs to supervise the representation at successive measurement times along each recording.
We then discard the layers and heads added for this stage and evaluate the frozen encoder on two external clinical cohorts.
With 1.2 million parameters, the self-supervised encoder achieves performance comparable to AnyPPG, the strongest existing PPG foundation model, and better than the others, including in forecasting intraoperative hypotension.
Continued pretraining further improves blood-pressure estimation across two cohorts and two probing protocols, and the encoder remains level with or above AnyPPG when AnyPPG receives the same continued pretraining.
With these layers and heads kept, increasing available context to two hours improves estimation for most targets.
Cardiac-cycle chunking improves several clinical estimates over fixed-stride chunking.

\end{abstract}

\section{Introduction}\label{sec:intro}

\begin{figure}[t]
\centering
\IfFileExists{figures/physio_hnet_overall.pdf}
    {\includegraphics[width=0.88\linewidth]{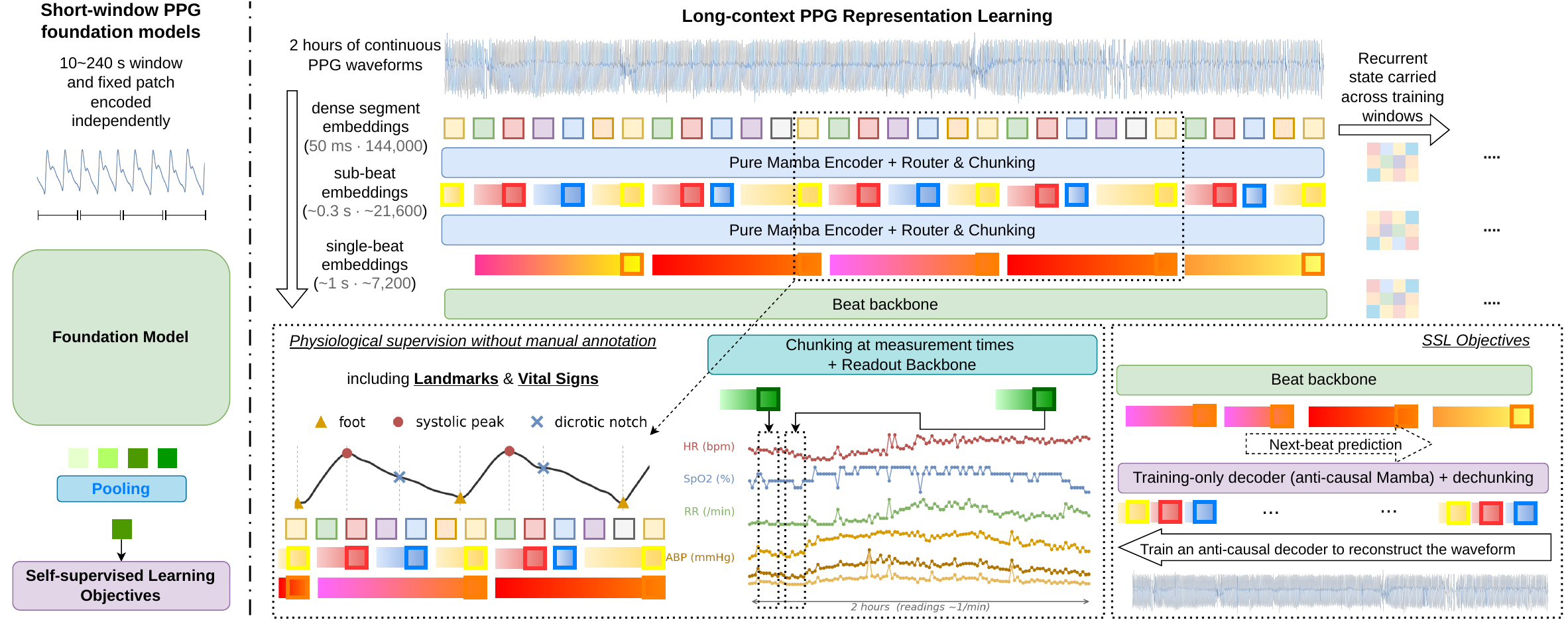}}
  {\fbox{\parbox{0.9\linewidth}{\centering\vspace{3em}figure file missing\vspace{3em}}}}
\caption{Comparison of independent-window encoding and the Physio-HNet streaming hierarchy.
\textbf{Left:} fixed-length windows are encoded independently. \textbf{Right:} waveform
tokens are progressively compressed into sub-beat and beat representations, with recurrent state carried across training windows. At inference there are no windows. \textbf{Bottom:} waveform landmarks and cardiac cycles supervise segmentation and routine vital signs supervise the representation during continued pretraining.
Illustrative embedding counts assume a heart rate of 60\,bpm. All signals shown are real
recordings.}
\label{fig:teaser}
\end{figure}

Photoplethysmography (PPG), recorded routinely by bedside monitors and wearable devices, contains information at multiple temporal scales: morphology within a cardiac cycle, rhythm across successive beats, and physiological changes over minutes to hours \citep{charlton2023roadmap}. Existing foundation models for PPG and ECG  \citep{pillai2025papagei,pulseppg2025,anyppg2026,sigmappg2026,gptppg2025,ecgfounder2025,heartgpt2024}, however, organize signals on a fixed temporal grid and encode short windows of seconds to minutes independently, as do the patch-based general time-series models \citep{nie2023patchtst,das2024timesfm}. Fixed-length units can divide physiologically meaningful structures, such as cardiac cycles, across multiple representations, while independent window encoding prevents the encoder from carrying information from one window to the next (Figure~\ref{fig:teaser}, left). Consequently, any integration of longer context must be performed by a downstream model. For the encoder itself to learn from such long context, it must compress the input, because two hours of PPG span 144{,}000 tokens even at 50\,ms per token. These problems motivate three design choices that depend on one another: how to form representation units, how to accumulate temporal context across them, and how to supervise what that accumulated context retains.

We introduce Physio-HNet, a causal hierarchical PPG encoder that adapts dynamic chunking \citep{hwang2025hnet} to physiological structure and
combines it with recurrent state to extend the context of PPG representation learning from seconds to hours. H-Net learns its boundaries without supervision, represents each chunk by the vector at its start, and keeps at inference a decoder that receives a residual path from the encoder. In Physio-HNet, automatically detected waveform landmarks \citep{goda2024pyppg} supervise sub-beat
boundaries, while cardiac-cycle structure guides the chunking of beat-level
segments. When a chunk closes, its final causal state becomes one input to the next level, progressively compressing the waveform into a sequence of beat-level representations about fifteen times shorter than the token sequence. Causal state-space networks
\citep{gu2024mamba,dao2024mamba2} maintain recurrent state through the recording, allowing these representations to incorporate preceding context (Figure~\ref{fig:teaser}, right). Dynamic chunking and recurrent state therefore serve complementary roles: the hierarchy organizes and compresses
local structure, while the state carries information over time. During
self-supervised pretraining, a training-only decoder reconstructs the waveform through the hierarchy with no skip connection from the encoder, encouraging the compressed representations to retain signal information. The design targets quasi-periodic waveforms with detectable landmarks, and all experiments use PPG.

Objectives defined on the waveform alone reward modelling the waveform rather than the physiological state behind it. Continued pretraining with vital-sign supervision supervises the representation at every recorded measurement along a stream. Heart rate, respiratory rate, oxygen saturation, and blood pressures are the targets.
Their values enter as targets and never as encoder
inputs. As a training procedure, the stage is supervised multi-task fine-tuning with the retained self-supervised objectives, which regularize the
representation and its segmentation rather than holding them fixed.
The layers and heads added for continued pretraining are discarded before downstream probing, leaving a reusable encoder.

After self-supervised pretraining, the 1.2-million-parameter encoder performs comparably to AnyPPG, the strongest existing PPG foundation model, and better than the others, including in forecasting intraoperative hypotension. Continued pretraining further improves blood-pressure estimation across external emergency-department and operating-room cohorts. Physio-HNet then has significantly higher blood-pressure $R^2$ than AnyPPG in the operating room under the static probe, and it remains level with or above AnyPPG when AnyPPG receives the same continued pretraining. Increasing the available context to two hours improves estimation for most targets. Within the same hierarchy, cardiac-cycle chunking achieves higher $R^2$ than fixed-stride chunking on all six clinical targets after continued pretraining, and its sub-beat boundaries fall on the same 50\,ms token as detected landmarks (F1 .82, against .18 for a rate-matched grid). Our contributions are:
\begin{itemize}[leftmargin=1.9em,itemsep=1pt,topsep=3pt,parsep=0pt]
\item[\ding{182}] \textbf{Cardiac-cycle chunking:} a hierarchical PPG encoder whose sub-beat and beat boundaries are guided by automatically
derived physiological structure
(\S\ref{sec:method-encoder},~\S\ref{sec:method-chunking}).
\item[\ding{183}] \textbf{Continuous long-context modeling:} hierarchical
compression combined with causal recurrent state to accumulate waveform information through hours of recording
(\S\ref{sec:method-encoder},~\S\ref{sec:results-context}).
\item[\ding{184}] \textbf{Continued pretraining with vital-sign supervision:}
repeated vital-sign supervision along individual recordings that shapes
evolving representations and improves their transfer to external clinical
cohorts
(\S\ref{sec:method-readout},~\S\ref{sec:results-external}).
\end{itemize}

\section{Related work}\label{sec:related}

\protect\textbf{PPG and physiological foundation models.} Released PPG foundation models \citep{pillai2025papagei,pulseppg2025,anyppg2026,sigmappg2026,gptppg2025} and single-lead ECG models \citep{ecgfounder2025,heartgpt2024} are pretrained on windows of seconds to minutes and encode each window independently. HeartLang tokenizes ECG into heartbeats with a QRS-based tokenizer \citep{jin2025heartlang}, and MELP aligns ECG with text at the token, beat and rhythm levels \citep{wang2025melp}. State-space models have been applied to ECG \citep{mehari2023ssm,avramidis2023wildecg,qiang2024ecgmamba} and, after condensing the input into RR intervals or encoded windows, to hour-long contexts \citep{lee2026afmamba,wang2025uniphylab}. Physio-HNet instead learns cardiac-cycle units from the raw waveform and carries their state forward through the recording (App.~\ref{app:related}).

\protect\textbf{Physiological supervision.} Physiological knowledge usually enters through handcrafted features or preprocessing \citep{goda2024pyppg,akselrod1981power,taskforce1996hrv,charlton2023roadmap} or through cross-modal supervision from simultaneously recorded signals \citep{shafiq2026cardiostate,chen2026bridging}. Physio-HNet uses it as supervision at two scales, with landmarks and cardiac cycles supervising segmentation and routine vital signs supervising the representation.

\textbf{Dynamic chunking.} H-Net \citep{hwang2025hnet} introduces hierarchical, data-dependent chunking based on the similarity of adjacent hidden states. Physio-HNet adapts this mechanism to PPG by supervising the learned routers with automatically detected landmarks and cardiac-cycle structure during training; the detector is not required at inference. Additional discussion of these approaches appears in App.~\ref{app:related}.

\section{Method}\label{sec:method}

We introduce Physio-HNet, a causal hierarchical encoder for long-context PPG, trained in two stages, self-supervised pretraining followed by continued pretraining with vital-sign supervision. App.~\ref{app:terms} lists the terms used throughout. The architecture is designed for quasi-periodic waveforms whose landmarks can be detected automatically. All experiments in this work use PPG; extension to other waveforms, such as ECG, remains to be evaluated. Figure~\ref{fig:architecture} summarizes the framework;
component details are in App.~\ref{app:components}.

\subsection{Causal hierarchical encoding and compression}
\label{sec:method-encoder}\label{sec:method-hierarchy}

\begin{figure}[t]
\centering
\IfFileExists{figures/physio_hnet_architecture.pdf}
  {\includegraphics[width=0.88\linewidth]{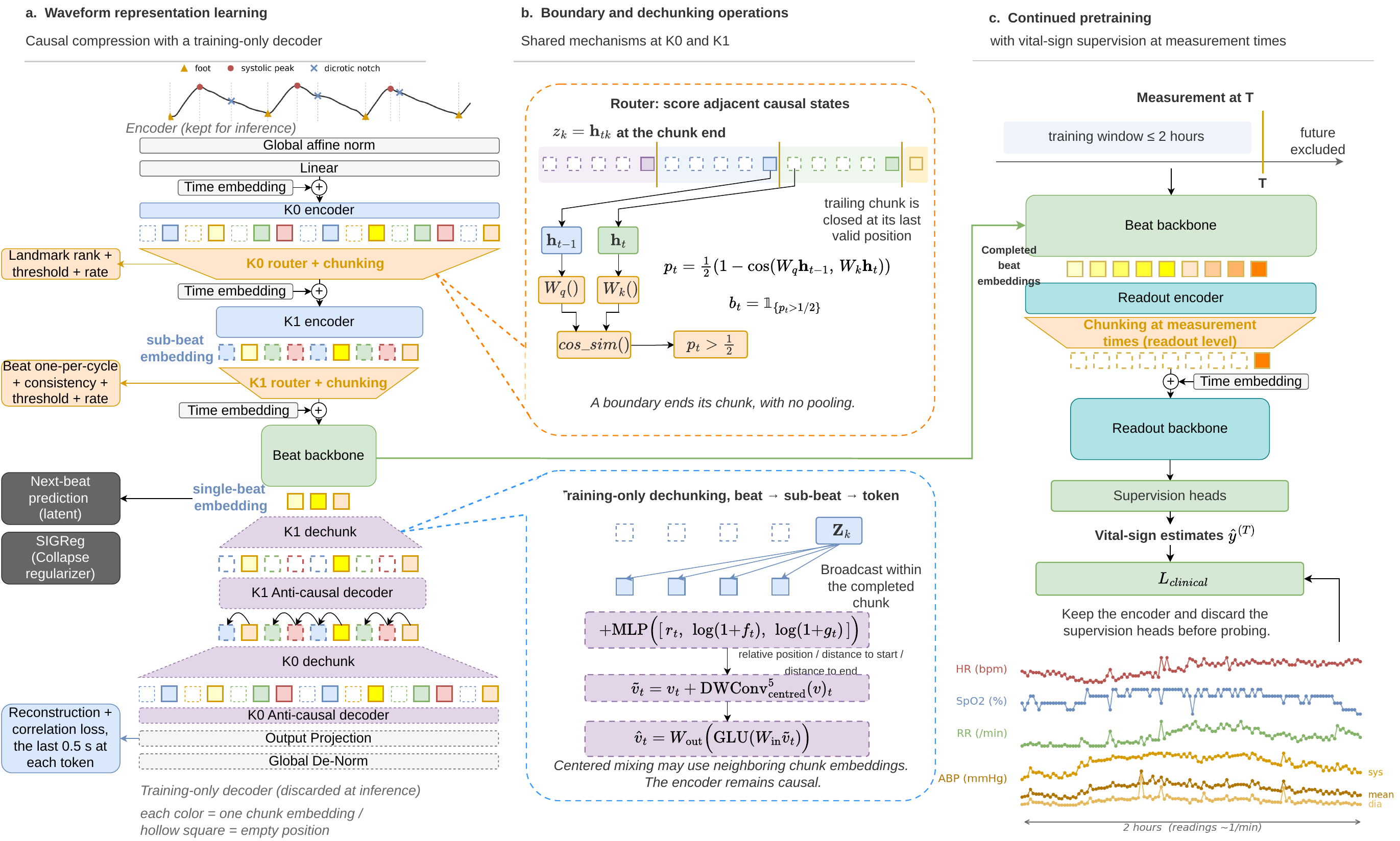}}
  {\fbox{\parbox{0.9\linewidth}{\centering\vspace{3em}figure file missing\vspace{3em}}}}
\caption{Physio-HNet architecture and training. \protect\textbf{(a)} Causal hierarchical encoding with physiological boundary supervision and a training-only decoder. \protect\textbf{(b)} Boundary scoring, chunk-end state selection and the dechunking of the training-only decoder at the sub-beat and beat levels. \protect\textbf{(c)} Continued pretraining with vital-sign supervision at measurement times, using the waveform up to each measurement time. The training-only decoder, the readout level and the supervision heads are discarded before downstream probing.}
\label{fig:architecture}
\end{figure}

The upper path in Figure~\ref{fig:architecture}a shows the 
1.2\,M-parameter encoder used during self-supervised pretraining. The input is a single PPG channel, a univariate time series sampled at 40\,Hz. It undergoes fixed
dataset-level affine normalization, then every two non-overlapping
samples are linearly projected into one token, so each token spans 50\,ms (20 tokens per second). At the sub-beat level (K0), an encoder and router learn units whose boundaries are encouraged to align with successive waveform landmarks; the beat level (K1) groups these into beat units intended to follow cardiac cycles (\S\ref{sec:method-chunking}), subject to the window
boundary handling below. A beat backbone produces contextual
embeddings $\{\bemb_i\}$. Time embeddings enter each encoder-path
stack. All stacks use causal Mamba-2 blocks \citep{dao2024mamba2},
modified to accept and return recurrent states in multi-token
forward passes.

Both compression levels select chunk-end states
(Figure~\ref{fig:architecture}b):
\begin{equation}
\ctok_t^{(\ell)}=\mathcal{E}_{\ell}(\lvin_{\leq t}^{(\ell)}),
\qquad
\lvin_k^{(\ell+1)}=\ctok_{t_k^{(\ell)}}^{(\ell)},
\end{equation}
where $t_k^{(\ell)}$ closes chunk $k$. Unlike the start-of-chunk
convention of \citet{hwang2025hnet}, the final state has processed
the entire chunk, can retain earlier context, and aligns the
coarse representation with the time it becomes available.
No pooling is required.

At both levels, trailing chunks close at the last valid position
of each training window, so a cardiac cycle crossing a window
boundary can be split into separate units. Recurrent states, however, persist across consecutive training windows within an encounter and are detached at window boundaries to truncate backpropagation. At inference there are no windows, and the state runs forward through the whole encounter. States are reset between encounters. Thus, self-supervised pretraining on five-minute windows
can carry earlier context; continued pretraining uses up to two hours of context.

The pretraining hierarchy ends at the beat level.
Continued pretraining adds the readout level
in Figure~\ref{fig:architecture}c (\S\ref{sec:method-readout}).
The decoder (the lower path in Figure~\ref{fig:architecture}a) is used only in training (\S\ref{sec:method-objectives}). Implementation and
architecture details appear in App.~\ref{app:components} and
App.~\ref{app:arch}.

\subsection[Cardiac-cycle chunking]{Cardiac-cycle chunking}
\label{sec:method-chunking}

K0 and K1 score adjacent causal states to identify chunk boundaries
(Figure~\ref{fig:architecture}b):
\begin{equation}
p_t=\tfrac{1}{2}\left(1-\cos(W_q\ctok_{t-1},\,W_k\ctok_t)\right),
\qquad
b_t=\mathbb{1}_{\{p_t>1/2\}}.
\end{equation}
Beyond the learned projections $W_q$ and $W_k$, there is no separate scoring network or additional temporal receptive field, so boundary supervision
acts directly on the encoder representations.
H-Net trains the same kind of router only end to end, with a ratio loss on the compression rate \citep{hwang2025hnet}; Physio-HNet additionally supervises where its boundaries fall.
Training targets come from landmarks, defined as in \citet{goda2024pyppg} and found by an automatic derivative-based detector (App.~\ref{app:fiducials}), and from detected cardiac cycles; the detector is not required at inference.

At K0, pulse feet, systolic peaks, and dicrotic notches define
boundary targets. A ranking loss assigns higher boundary scores to detected
landmarks than to neighbouring non-landmark positions, a
threshold loss calibrates scores to
the operating point, and a rate loss controls boundary counts.
Missing detections are masked.
At K1, supervision encourages one boundary per cardiac cycle, always at the same sub-beat boundary within the cycle, without prescribing a particular
landmark or enforcing equal beat durations.

During self-supervised pretraining, hard selection prevents representation
losses from directly updating router parameters; boundary losses
train the routers,
while both objective types update the underlying encoder states.
Window-end closure follows \S\ref{sec:method-encoder}.
Full objectives and detection details appear in
App.~\ref{app:components} and App.~\ref{app:fiducials}.

\subsection{Self-supervised objectives}
\label{sec:method-objectives}

The training-only decoder reconstructs the waveform from
compressed beat representations (Figure~\ref{fig:architecture}a,b).
Dechunking broadcasts each beat embedding onto its sub-beat positions and each sub-beat embedding onto its tokens, and adds within-chunk position features before anti-causal decoding. The decoder uses the chunk embeddings produced at chunk closure. It may combine later ones for reconstruction, but introduces no
future inputs into the encoder's causal forward computation.
No encoder skip connection bypasses the compression bottlenecks.
This differs from H-Net, whose decoder also receives a residual path from the encoder and is kept for autoregressive prediction \citep{hwang2025hnet}. Our decoder instead tests what each unit representation retains. It is used only in training and discarded at inference.
At each token, a shared output head reconstructs the 0.5\,s of waveform $w_t$ that ends at that token, so each representation must recall the signal it has just encoded:
\begin{equation}
\loss{recall}=\big\|\hat{w}_t-w_t\big\|_{\mathrm{masked}}^2,
\qquad
\loss{corr}=1-\rho(\hat{w}_t,w_t),
\end{equation}
where both terms are averaged over valid positions and $\rho$
is Pearson correlation within each $w_t$.
We refer to this reconstruction objective as \emph{recall} in the tables. The correlation term measures morphological agreement independently of the positive amplitude scale and offset of each $w_t$.

We also evaluate latent next-beat prediction,
$\loss{nbp}=1-\cos(\psi(\bemb_i),\,\sg[\bemb_{i+1}])$,
where $\psi$ is a predictor and $\sg$ denotes stop-gradient.
A separate SIGReg collapse regularizer
\citep{balestriero2025lejepa} acts on beat embeddings and remains
active when next-beat prediction is removed.

Pretraining combines these objectives with the boundary losses
of \S\ref{sec:method-chunking}. The main model retains reconstruction, correlation, boundary supervision, and collapse regularization,
omitting next-beat prediction based on the objective ablation
(\S\ref{sec:results-inversion}). Full definitions, loss weights,
and the rationale for anti-causal decoding appear in
App.~\ref{app:components} and App.~\ref{app:arch}.

\subsection[Continued pretraining with vital-sign supervision]{Continued pretraining with vital-sign supervision}
\label{sec:method-readout}

Waveform self-supervision alone does not show how physiological state evolves, so continued pretraining supervises the representation with routine vital signs to teach it long-range regularities. Continued pretraining adds a readout level above the beat backbone (Figure~\ref{fig:architecture}c). A causal readout encoder processes beat embeddings and divides them into chunks at the times the vital signs are measured, in place of a learned router, so that each chunk ends at a measurement time $T$. The chunk is represented by the last beat-level state at or before $T$, so no waveform after $T$ is used. A readout backbone processes the sequence of these chunk representations, and from each one the supervision heads estimate the vital signs measured at its $T$.
Together, the readout level and supervision heads form the clinical readout. Measurement values provide supervision only, never encoder inputs.
The entire encoder, including its routers, is updated jointly with the added readout level and training-only decoder.

We use heart rate, respiratory rate, oxygen saturation, and
systolic, diastolic, and mean blood pressure as supervision:
\begin{equation}
\mathcal{L}_{\mathrm{cont}}
=
\loss{clinical}
+
w_{\mathrm{ssl}}\mathcal{L}_{\mathrm{SSL}},
\qquad w_{\mathrm{ssl}}=0.1,
\end{equation}
where $\loss{clinical}$ is an $L_1$ loss on observed, normalized
targets at successive measurement times, and
$\mathcal{L}_{\mathrm{SSL}}$ retains the self-supervised pretraining objectives.

A straight-through gradient path is enabled for routing during
this stage. The retained self-supervised objectives regularize the
representations and segmentation during continued pretraining.
Each training window contains up to two hours of one patient's waveform, supervised at observed measurement times throughout. The readout level and supervision heads are subsequently discarded, while the encoder
is frozen for downstream probing. Details appear in
App.~\ref{app:readout} and App.~\ref{app:arch}.

\section{Pretraining and datasets}
\label{sec:setup}

\textbf{Pretraining data and configurations.}
Physio-HNet is pretrained on approximately 24,800 hours of
40\,Hz ICU PPG from 47,034 encounters and 39,481
patients at one academic center. The corpus contains 297,219
five-minute windows, split 90/5/5 by encounter; 555 patients
appear across splits through repeated admissions. We apply
no additional signal-quality filtering.
Four chunking variants share the pretraining data, encoder architecture, and
optimization budget of 400k steps over 96 waveform recordings streamed in parallel. A1 uses a convolutional router with landmark supervision;
A2 (Physio-HNet) uses the physiologically supervised pairwise
router; B uses the same router without boundary-location
supervision; and C uses fixed-stride chunking.
We evaluate waveform reconstruction and next-beat prediction separately
and jointly, retaining SIGReg throughout. Boundary settings
and training hyperparameters appear in
App.~\ref{app:variants} and App.~\ref{app:arch}.

\textbf{Continued pretraining.}
We pair PPG with routine vital signs and arterial pressures
in MIMIC-III \citep{johnson2016mimic,moody2020mimic3wdb}, using 3140/645/651
training/validation/test encounters and two-hour windows.
Measurements are charted every 60\,s; arterial
pressures are available for approximately one third of test
encounters. The training procedure follows
\S\ref{sec:method-readout}, with each variant's objective
configuration selected as described in
\S\ref{sec:results-inversion}. The held-out split supports
the context and boundary evaluations below.
Settings, window counts and target processing are in App.~\ref{app:readout}.

\textbf{External evaluation datasets.}
We evaluate transfer on MOVER operating-room
\citep{mover2023} and MC-MED emergency-department recordings
\citep{mcmed2025}, neither used in either pretraining stage
of Physio-HNet. Both provide PPG and measurements of heart rate, oxygen saturation,
respiratory rate, and systolic, diastolic, and mean pressure.
Clinical splits are formed at the encounter level.
Preprocessing, target availability, and split details appear
in App.~\ref{app:baselines}.

\textbf{Auxiliary benchmark datasets.}
Four datasets from the benchmark suite of \citet{kataria2025generalist}, namely WESAD, Stanford atrial
fibrillation, Pulse Transit Time PPG, and Real-World PPG,
cover affective state, arrhythmia, activity, and identity. They complement the clinical cohorts in three ways. First, they include wrist recordings from wearable devices and tasks unrelated to the vital signs of continued pretraining, so they test generalization. Second, their segments of 6 to 25\,s match the setting of the released encoders, so they test whether an encoder built for hour-long context also works on short windows. Third, they show how each self-supervised objective acts on each variant (\S\ref{sec:results-inversion}).
All four datasets are held out from both stages of encoder
training.
Dataset references and splits appear in
App.~\ref{app:baselines}; evaluation criteria are specified in \S\ref{sec:results-inversion}.

\section{Results}
\label{sec:results}

\subsection{Transfer of the frozen representation}
\label{sec:results-external}

We compare Physio-HNet, before and after continued pretraining, with HeartGPT-PPG \citep{heartgpt2024},
PaPaGei-S \citep{pillai2025papagei}, AnyPPG
\citep{anyppg2026}, and SIGMA-PPG \citep{sigmappg2026}, as well as two general time-series models, Chronos \citep{ansari2024chronos} and MOMENT \citep{goswami2024moment}, and handcrafted pyPPG features \citep{goda2024pyppg},
on the two external cohorts, using static and recurrent probes
trained on frozen embeddings and evaluated at the same
measurement times (Table~\ref{tab:probe}). The encoder checkpoints are the
validation-selected ones and the probes themselves train to a fixed
budget and are tested once; native encoder windows, embedding widths,
and output rates remain model-specific (App.~\ref{app:baselines}).

Before any vital-sign supervision, the 1.2-million-parameter SSL encoder is level with AnyPPG, the strongest released encoder, on blood pressure in every cohort--probe setting except mean pressure under the static probe in the emergency department, which supplies about $72\%$ of AnyPPG's pretraining corpus. Continued pretraining improves blood-pressure estimation in every setting. Physio-HNet is then significantly higher than AnyPPG on all three pressures under the static probe in the operating room, a cohort no encoder was pretrained on, and AnyPPG is not significantly higher in any setting (Table~\ref{tab:boot}, App.~\ref{app:baselines}). Because the released encoders receive no vital-sign supervision, this comparison also credits the training recipe, so we apply the same continued pretraining to AnyPPG (AnyPPG \emph{+ vitals} in Table~\ref{tab:probe}). Physio-HNet remains significantly higher on diastolic pressure in the operating room under the static probe and on systolic pressure in the emergency department under the recurrent probe, and the two are close elsewhere. Trained from scratch on the vital signs, the architecture stays below the SSL encoder on blood pressure, a flat model of the same size stays below Physio-HNet, and continued pretraining without the self-supervised terms is level or slightly lower (Table~\ref{tab:probe-arms}).

We exclude two columns from encoder comparisons. Oxygen saturation is not directly determined by single-wavelength PPG,
and operating-room respiratory rate is a sparsely charted
ventilator parameter (App.~\ref{app:baselines}). After continued pretraining, the encoder reaches $R^2=.217$ on emergency-department
respiratory rate under the recurrent probe.

\begin{table}[tb]
\centering\tiny\setlength{\tabcolsep}{0.5pt}
\caption{Frozen-encoder performance on MC-MED and MOVER under static and recurrent probing.
Values are the mean and standard deviation of $R^2$ and MAE over five probe-training seeds.
\emph{SSL} and \emph{+ vitals} are Physio-HNet before and after continued pretraining. AnyPPG \emph{+ vitals} is AnyPPG after continued pretraining on the same MIMIC-III data and training schedule. Only the rows after continued pretraining saw vital-sign labels (\S\ref{sec:results-external}). Chronos and MOMENT are general time-series models, and pyPPG features are handcrafted (App.~\ref{app:baselines}). MAE is in bpm for heart rate, percentage points for oxygen saturation, breaths
per minute for respiratory rate and mmHg for the pressures. Blue marks the highest $R^2$ within
a cohort-probe block and shading identifies the rows after continued pretraining; grey marks the two columns
excluded from encoder comparisons (\S\ref{sec:results-external}). Paired patient-level intervals for the differences from AnyPPG are in Table~\ref{tab:boot} (App.~\ref{app:baselines}).}
\label{tab:probe}
\begin{tabular}{lcccccccccccc}
\toprule
& \multicolumn{2}{c}{HR} & \multicolumn{2}{c}{SpO$_2$} & \multicolumn{2}{c}{RR} & \multicolumn{2}{c}{NBP-S} & \multicolumn{2}{c}{NBP-D} & \multicolumn{2}{c}{NBP-M} \\
\cmidrule(lr){2-3} \cmidrule(lr){4-5} \cmidrule(lr){6-7} \cmidrule(lr){8-9} \cmidrule(lr){10-11} \cmidrule(lr){12-13}
& $R^2$ & MAE & $R^2$ & MAE & $R^2$ & MAE & $R^2$ & MAE & $R^2$ & MAE & $R^2$ & MAE \\
\midrule
\multicolumn{13}{l}{\emph{Static probe}, emergency department (MC-MED)} \\
\quad HeartGPT-PPG & .845{\fontsize{4.3}{4.3}\selectfont$\pm$.012} & 3.62{\fontsize{4.3}{4.3}\selectfont$\pm$0.33} & \cellcolor{gray!12}$-$.042{\fontsize{4.3}{4.3}\selectfont$\pm$.076} & \cellcolor{gray!12}1.57{\fontsize{4.3}{4.3}\selectfont$\pm$0.14} & .053{\fontsize{4.3}{4.3}\selectfont$\pm$.063} & 3.45{\fontsize{4.3}{4.3}\selectfont$\pm$0.10} & .164{\fontsize{4.3}{4.3}\selectfont$\pm$.028} & 16.31{\fontsize{4.3}{4.3}\selectfont$\pm$0.27} & .087{\fontsize{4.3}{4.3}\selectfont$\pm$.057} & 11.34{\fontsize{4.3}{4.3}\selectfont$\pm$0.34} & .101{\fontsize{4.3}{4.3}\selectfont$\pm$.057} & 11.54{\fontsize{4.3}{4.3}\selectfont$\pm$0.31} \\
\quad PaPaGei-S & .795{\fontsize{4.3}{4.3}\selectfont$\pm$.023} & 4.53{\fontsize{4.3}{4.3}\selectfont$\pm$0.47} & \cellcolor{gray!12}$-$.067{\fontsize{4.3}{4.3}\selectfont$\pm$.083} & \cellcolor{gray!12}1.57{\fontsize{4.3}{4.3}\selectfont$\pm$0.10} & .075{\fontsize{4.3}{4.3}\selectfont$\pm$.069} & 3.41{\fontsize{4.3}{4.3}\selectfont$\pm$0.12} & .092{\fontsize{4.3}{4.3}\selectfont$\pm$.025} & 17.06{\fontsize{4.3}{4.3}\selectfont$\pm$0.18} & .055{\fontsize{4.3}{4.3}\selectfont$\pm$.026} & 11.59{\fontsize{4.3}{4.3}\selectfont$\pm$0.16} & .057{\fontsize{4.3}{4.3}\selectfont$\pm$.026} & 11.85{\fontsize{4.3}{4.3}\selectfont$\pm$0.13} \\
\bottomrule
\end{tabular}
\end{table}

\subsection{Long context beyond a fixed window}
\label{sec:results-context}

\begin{figure}[t]
\centering
\includegraphics[width=\linewidth]{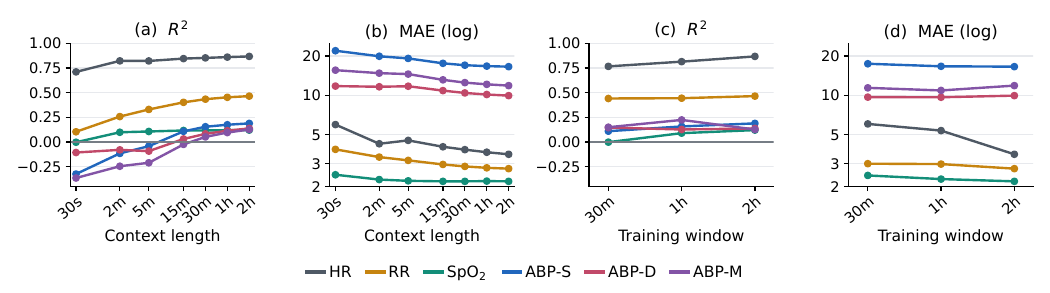}
\caption{Encoder after continued pretraining, with its clinical readout attached, on held-out MIMIC-III recordings, against the context available
at evaluation \textbf{(a,\,b)} and against the processing window each model was trained with
\textbf{(c,\,d)}. $R^2$ and MAE in each target's own unit, MAE on a logarithmic scale. The
two-hour point of (c,\,d) is the checkpoint of (a,\,b), and the two horizontal axes are not
comparable. Numerical values for (a,\,b) are in Table~\ref{tab:context}.}
\label{fig:context}
\end{figure}

To test whether the encoder after continued pretraining benefits from longer context, we evaluate A2 (self-supervised pretraining with reconstruction only, then continued pretraining on MIMIC-III) with its clinical readout attached, at seven context lengths on the held-out split. The validation-selected checkpoint, readout and heads remain fixed.
All context lengths are scored on the same vital-sign measurements, each preceded by at least two hours of recording. For each measurement and each context length $C$, the encoder receives the preceding $C$ of recording as one input with the recurrent state set to zero at its start, so that each estimate uses exactly $C$ of context, and no waveform after the measurement time is used (App.~\ref{app:context}). This zero start is a control of the experiment; elsewhere the state runs forward from the start of the encounter (\S\ref{sec:method-encoder}).
All targets improve from the shortest context to two hours, but
their responses differ (Figure~\ref{fig:context}). Heart rate gains
most between thirty seconds and two minutes, oxygen saturation
largely plateaus after fifteen minutes, and respiratory rate
continues improving with longer context. Pressure $R^2$ becomes
positive by fifteen minutes for systolic and diastolic pressure
and by thirty minutes for mean pressure, with further gains
through two hours.
A sanity check confirms that the context is carried by the recurrent state. When such an input is split into two windows, carrying the state across the boundary between them and resetting it there give different estimates (App.~\ref{app:context}).

We also examine the effect of the training-window length. Panels
(c) and (d) compare models trained with thirty-minute, one-hour
and two-hour processing windows, each carrying recurrent state across six consecutive hours of waveform recording, holding the state-carry duration
constant while varying the backpropagation window. Each model is
evaluated at its own window length. The training windows start at thirty minutes because the vital-sign targets are
charted once a minute, so shorter windows contain few measurements each. Heart rate, respiratory rate, oxygen saturation and
systolic pressure improve with longer windows, heart-rate $R^2$
rising from $.766$ to $.867$, whereas diastolic and mean pressure are best at one hour, mean-pressure $R^2$ falling from
$.224$ there to $.127$ at two hours.

\protect\textbf{Forecasting hypotension.} On MOVER, a probe on each frozen encoder predicts whether cuff mean pressure falls below 65\,mmHg within 5, 10 or 15 minutes (Table~\ref{tab:hypotension}, App.~\ref{app:hypotension}). With an LSTM reading the preceding hour, the SSL encoder is level with AnyPPG, and with the last bin alone its AUROC is higher. After continued pretraining, carrying the state instead of resetting it every 60\,s raises AUROC at 10 and 15 minutes and AUPRC at 5 and 10 minutes under the LSTM.

\begin{table}[t]
\centering\tiny\setlength{\tabcolsep}{1pt}
\caption{Hypotension forecasting on MOVER from frozen encoders, with positive rates of 8.1\%, 12.5\% and 15.4\% at 5, 10 and 15 minutes. The LSTM reads the 60\,s bins of at least the preceding hour, and the last-bin probe only the last bin. Values are the mean and standard deviation over five probe seeds.}
\label{tab:hypotension}
\begin{tabular}{@{}lcccccccccccc@{}}
\toprule
& \multicolumn{3}{c}{LSTM, AUROC} & \multicolumn{3}{c}{LSTM, AUPRC} & \multicolumn{3}{c}{Last bin, AUROC} & \multicolumn{3}{c}{Last bin, AUPRC} \\
\cmidrule(lr){2-4} \cmidrule(lr){5-7} \cmidrule(lr){8-10} \cmidrule(lr){11-13}
& 5\,min & 10\,min & 15\,min & 5\,min & 10\,min & 15\,min & 5\,min & 10\,min & 15\,min & 5\,min & 10\,min & 15\,min \\
\midrule
 Physio-HNet {\scriptsize(SSL)} & .704{\fontsize{4.3}{4.3}\selectfont$\pm$.004} & .674{\fontsize{4.3}{4.3}\selectfont$\pm$.005} & .660{\fontsize{4.3}{4.3}\selectfont$\pm$.006} & .165{\fontsize{4.3}{4.3}\selectfont$\pm$.003} & .222{\fontsize{4.3}{4.3}\selectfont$\pm$.003} & .255{\fontsize{4.3}{4.3}\selectfont$\pm$.004} & .683{\fontsize{4.3}{4.3}\selectfont$\pm$.001} & .655{\fontsize{4.3}{4.3}\selectfont$\pm$.001} & .636{\fontsize{4.3}{4.3}\selectfont$\pm$.001} & .143{\fontsize{4.3}{4.3}\selectfont$\pm$.001} & .198{\fontsize{4.3}{4.3}\selectfont$\pm$.002} & .228{\fontsize{4.3}{4.3}\selectfont$\pm$.001} \\
Physio-HNet {\scriptsize(+ vitals)} & .705{\fontsize{4.3}{4.3}\selectfont$\pm$.001} & .681{\fontsize{4.3}{4.3}\selectfont$\pm$.001} & .676{\fontsize{4.3}{4.3}\selectfont$\pm$.002} & .181{\fontsize{4.3}{4.3}\selectfont$\pm$.004} & .235{\fontsize{4.3}{4.3}\selectfont$\pm$.003} & .266{\fontsize{4.3}{4.3}\selectfont$\pm$.002} & .690{\fontsize{4.3}{4.3}\selectfont$\pm$.001} & .660{\fontsize{4.3}{4.3}\selectfont$\pm$.001} & .641{\fontsize{4.3}{4.3}\selectfont$\pm$.001} & .150{\fontsize{4.3}{4.3}\selectfont$\pm$.001} & .196{\fontsize{4.3}{4.3}\selectfont$\pm$.001} & .220{\fontsize{4.3}{4.3}\selectfont$\pm$.001} \\
\addlinespace[2pt]
HeartGPT-PPG & .621{\fontsize{4.3}{4.3}\selectfont$\pm$.013} & .610{\fontsize{4.3}{4.3}\selectfont$\pm$.009} & .608{\fontsize{4.3}{4.3}\selectfont$\pm$.009} & .123{\fontsize{4.3}{4.3}\selectfont$\pm$.006} & .181{\fontsize{4.3}{4.3}\selectfont$\pm$.006} & .219{\fontsize{4.3}{4.3}\selectfont$\pm$.006} & .564{\fontsize{4.3}{4.3}\selectfont$\pm$.004} & .545{\fontsize{4.3}{4.3}\selectfont$\pm$.002} & .533{\fontsize{4.3}{4.3}\selectfont$\pm$.003} & .099{\fontsize{4.3}{4.3}\selectfont$\pm$.001} & .141{\fontsize{4.3}{4.3}\selectfont$\pm$.001} & .167{\fontsize{4.3}{4.3}\selectfont$\pm$.001} \\
PaPaGei-S & .605{\fontsize{4.3}{4.3}\selectfont$\pm$.004} & .602{\fontsize{4.3}{4.3}\selectfont$\pm$.003} & .603{\fontsize{4.3}{4.3}\selectfont$\pm$.002} & .122{\fontsize{4.3}{4.3}\selectfont$\pm$.002} & .184{\fontsize{4.3}{4.3}\selectfont$\pm$.002} & .223{\fontsize{4.3}{4.3}\selectfont$\pm$.002} & .536{\fontsize{4.3}{4.3}\selectfont$\pm$.002} & .530{\fontsize{4.3}{4.3}\selectfont$\pm$.002} & .527{\fontsize{4.3}{4.3}\selectfont$\pm$.001} & .092{\fontsize{4.3}{4.3}\selectfont$\pm$.000} & .138{\fontsize{4.3}{4.3}\selectfont$\pm$.000} & .166{\fontsize{4.3}{4.3}\selectfont$\pm$.000} \\
AnyPPG & .694{\fontsize{4.3}{4.3}\selectfont$\pm$.003} & .669{\fontsize{4.3}{4.3}\selectfont$\pm$.003} & .656{\fontsize{4.3}{4.3}\selectfont$\pm$.003} & .170{\fontsize{4.3}{4.3}\selectfont$\pm$.004} & .226{\fontsize{4.3}{4.3}\selectfont$\pm$.004} & .259{\fontsize{4.3}{4.3}\selectfont$\pm$.005} & .660{\fontsize{4.3}{4.3}\selectfont$\pm$.003} & .634{\fontsize{4.3}{4.3}\selectfont$\pm$.002} & .615{\fontsize{4.3}{4.3}\selectfont$\pm$.003} & .148{\fontsize{4.3}{4.3}\selectfont$\pm$.002} & .197{\fontsize{4.3}{4.3}\selectfont$\pm$.002} & .220{\fontsize{4.3}{4.3}\selectfont$\pm$.003} \\
SIGMA-PPG & .573{\fontsize{4.3}{4.3}\selectfont$\pm$.016} & .578{\fontsize{4.3}{4.3}\selectfont$\pm$.015} & .582{\fontsize{4.3}{4.3}\selectfont$\pm$.012} & .110{\fontsize{4.3}{4.3}\selectfont$\pm$.004} & .172{\fontsize{4.3}{4.3}\selectfont$\pm$.006} & .212{\fontsize{4.3}{4.3}\selectfont$\pm$.006} & .536{\fontsize{4.3}{4.3}\selectfont$\pm$.007} & .546{\fontsize{4.3}{4.3}\selectfont$\pm$.006} & .547{\fontsize{4.3}{4.3}\selectfont$\pm$.008} & .090{\fontsize{4.3}{4.3}\selectfont$\pm$.002} & .142{\fontsize{4.3}{4.3}\selectfont$\pm$.003} & .174{\fontsize{4.3}{4.3}\selectfont$\pm$.005} \\
Chronos & .596{\fontsize{4.3}{4.3}\selectfont$\pm$.020} & .594{\fontsize{4.3}{4.3}\selectfont$\pm$.021} & .596{\fontsize{4.3}{4.3}\selectfont$\pm$.022} & .113{\fontsize{4.3}{4.3}\selectfont$\pm$.011} & .173{\fontsize{4.3}{4.3}\selectfont$\pm$.016} & .212{\fontsize{4.3}{4.3}\selectfont$\pm$.020} & .511{\fontsize{4.3}{4.3}\selectfont$\pm$.000} & .525{\fontsize{4.3}{4.3}\selectfont$\pm$.001} & .525{\fontsize{4.3}{4.3}\selectfont$\pm$.001} & .083{\fontsize{4.3}{4.3}\selectfont$\pm$.000} & .131{\fontsize{4.3}{4.3}\selectfont$\pm$.000} & .161{\fontsize{4.3}{4.3}\selectfont$\pm$.000} \\
MOMENT & .588{\fontsize{4.3}{4.3}\selectfont$\pm$.004} & .581{\fontsize{4.3}{4.3}\selectfont$\pm$.002} & .580{\fontsize{4.3}{4.3}\selectfont$\pm$.002} & .120{\fontsize{4.3}{4.3}\selectfont$\pm$.002} & .178{\fontsize{4.3}{4.3}\selectfont$\pm$.002} & .216{\fontsize{4.3}{4.3}\selectfont$\pm$.002} & .539{\fontsize{4.3}{4.3}\selectfont$\pm$.001} & .525{\fontsize{4.3}{4.3}\selectfont$\pm$.001} & .519{\fontsize{4.3}{4.3}\selectfont$\pm$.001} & .095{\fontsize{4.3}{4.3}\selectfont$\pm$.000} & .138{\fontsize{4.3}{4.3}\selectfont$\pm$.000} & .166{\fontsize{4.3}{4.3}\selectfont$\pm$.000} \\
pyPPG features & .671{\fontsize{4.3}{4.3}\selectfont$\pm$.006} & .652{\fontsize{4.3}{4.3}\selectfont$\pm$.005} & .642{\fontsize{4.3}{4.3}\selectfont$\pm$.005} & .153{\fontsize{4.3}{4.3}\selectfont$\pm$.004} & .213{\fontsize{4.3}{4.3}\selectfont$\pm$.004} & .249{\fontsize{4.3}{4.3}\selectfont$\pm$.004} & .644{\fontsize{4.3}{4.3}\selectfont$\pm$.007} & .622{\fontsize{4.3}{4.3}\selectfont$\pm$.006} & .609{\fontsize{4.3}{4.3}\selectfont$\pm$.004} & .126{\fontsize{4.3}{4.3}\selectfont$\pm$.005} & .178{\fontsize{4.3}{4.3}\selectfont$\pm$.009} & .212{\fontsize{4.3}{4.3}\selectfont$\pm$.007} \\
\bottomrule
\end{tabular}
\end{table}

\subsection{Effect of boundary-location supervision}
\label{sec:results-boundary}
\begin{table}[tb]
\centering\tiny\setlength{\tabcolsep}{3pt}
\caption{Clinical estimation by the four variants on held-out MIMIC-III recordings,
after continued pretraining on that cohort. Each variant uses the objective configuration selected in
\S\ref{sec:results-inversion}; values are $R^2$ and MAE in each target's own unit, one run per variant. Blue marks the best value in a column and shading identifies A2.}
\label{tab:arms-clinical}
\begin{tabular}{lcccccccccccc}
\toprule
& \multicolumn{2}{c}{HR} & \multicolumn{2}{c}{SpO$_2$} & \multicolumn{2}{c}{RR} & \multicolumn{2}{c}{ABP-S} & \multicolumn{2}{c}{ABP-D} & \multicolumn{2}{c}{ABP-M} \\
\cmidrule(lr){2-3} \cmidrule(lr){4-5} \cmidrule(lr){6-7} \cmidrule(lr){8-9} \cmidrule(lr){10-11} \cmidrule(lr){12-13}
& $R^2$ & MAE & $R^2$ & MAE & $R^2$ & MAE & $R^2$ & MAE & $R^2$ & MAE & $R^2$ & MAE \\
\midrule
\quad A1 & \best{.922} & 2.95 & \best{.123} & 2.37 & .277 & 3.10 & .081 & 18.01 & .106 & 10.00 & \best{.217} & 11.25 \\
\ours \quad A2 & .915 & 3.23 & .113 & \best{2.35} & \best{.468} & \best{2.88} & \best{.139} & 17.06 & \best{.212} & \best{9.61} & .210 & 11.24 \\
\quad B & .917 & \best{2.90} & .089 & 2.44 & .375 & 3.20 & .024 & 18.47 & .118 & 9.88 & .210 & \best{11.07} \\
\quad C & .912 & 2.95 & .017 & \best{2.35} & .157 & 3.93 & .100 & \best{16.73} & $-$.464 & 13.40 & $-$.088 & 12.71 \\
\bottomrule
\end{tabular}
\end{table}

\providecommand{\civ}[3]{#1\,{\tiny[#2,\,#3]}}
\begin{table}[tb]
\centering\tiny\setlength{\tabcolsep}{7pt}
\caption{Ablation of waveform reconstruction and next-beat prediction within each of the four variants. Reconstruction is MSE and Pearson $r$; the downstream scores are AUROC for
emotion, atrial fibrillation and activity and macro-F1 for identity, from one probe-training
seed; brackets are 95\% bootstrap intervals over test examples. The shaded column is the four-task mean. Chronos and MOMENT are general time-series models (App.~\ref{app:baselines}). Blue marks the best score within a variant and a red rule the best over the whole
table, ties all marked. A dash marks a row trained without the reconstruction objective, which therefore has no reconstruction error.}
\label{tab:arms}
\begin{tabular}{l cc cccc >{\columncolor{ourrow}}c}
\toprule
& \multicolumn{2}{c}{Recon.} & WESAD & DeepBeat & PTT-PPG & Real-World & mean \\
& MSE & $r$ & emotion & AF & activity & identity & \\
\midrule
\multicolumn{8}{l}{\emph{A1}, supervised placement, convolutional router} \\
\quad both & 0.0059 & .964 & \civ{.73}{.71}{.75} & \best{\civ{.64}{.63}{.65}} & \civ{.62}{.59}{.66} & \civ{.99}{.99}{.99} & .745 \\
\quad recall only & \best{0.0039} & \best{.967} & \best{\civ{\gbest{.77}}{.75}{.80}} & \civ{.63}{.62}{.64} & \civ{.74}{.71}{.77} & \best{\civ{\gbest{1.00}}{1.00}{1.00}} & \best{.784} \\
\quad next-beat only & -- & -- & \civ{.71}{.69}{.74} & \civ{.63}{.62}{.64} & \best{\civ{.75}{.71}{.78}} & \civ{.94}{.94}{.95} & .760 \\
\addlinespace[2pt]
\multicolumn{8}{l}{\emph{\textbf{A2}}, \textbf{supervised placement, pairwise router}} \\
\quad both & 0.0080 & .960 & \best{\civ{\gbest{.77}}{.75}{.79}} & \civ{.68}{.67}{.69} & \civ{.67}{.64}{.70} & \civ{.99}{.98}{.99} & .776 \\
\quad recall only & \best{0.0053} & \best{.964} & \best{\civ{\gbest{.77}}{.75}{.79}} & \best{\civ{.72}{.71}{.73}} & \best{\civ{\gbest{.77}}{.74}{.80}} & \best{\civ{\gbest{1.00}}{1.00}{1.00}} & \best{\gbest{.812}} \\
\quad next-beat only & -- & -- & \civ{.66}{.64}{.69} & \civ{.53}{.52}{.54} & \civ{.54}{.51}{.58} & \civ{.85}{.84}{.86} & .647 \\
\addlinespace[2pt]
\multicolumn{8}{l}{\emph{B}, unsupervised placement, same router as A2} \\
\quad both & 0.0160 & .953 & \civ{.74}{.71}{.76} & \civ{.67}{.66}{.68} & \civ{.70}{.67}{.73} & \best{\civ{.99}{.99}{.99}} & .775 \\
\quad recall only & \best{0.0039} & \best{.962} & \best{\civ{.76}{.74}{.78}} & \best{\civ{.68}{.67}{.69}} & \best{\civ{.76}{.73}{.80}} & \civ{.98}{.98}{.99} & \best{.797} \\
\quad next-beat only & -- & -- & \civ{.74}{.71}{.76} & \civ{.62}{.61}{.63} & \civ{.69}{.66}{.73} & \civ{.95}{.94}{.95} & .751 \\
\addlinespace[2pt]
\multicolumn{8}{l}{\emph{C}, fixed stride, no router} \\
\quad both & 0.0008 & .974 & \best{\civ{.72}{.69}{.74}} & \best{\civ{\gbest{.75}}{.74}{.76}} & \best{\civ{.70}{.66}{.73}} & \best{\civ{.98}{.97}{.98}} & \best{.785} \\
\quad recall only & \best{0.0002} & \best{.975} & \civ{.62}{.59}{.64} & \civ{.57}{.56}{.58} & \civ{.69}{.66}{.72} & \civ{.84}{.83}{.86} & .680 \\
\quad next-beat only & -- & -- & \civ{.54}{.51}{.57} & \civ{.51}{.50}{.52} & \civ{.54}{.50}{.57} & \civ{.53}{.51}{.55} & .529 \\
\midrule
HeartGPT-PPG & -- & -- & \civ{.75}{.72}{.77} & \civ{.59}{.58}{.60} & \civ{\gbest{.77}}{.74}{.80} & \civ{.96}{.95}{.96} & .766 \\
PaPaGei-S & -- & -- & \civ{.67}{.65}{.70} & \civ{.56}{.55}{.57} & \civ{.72}{.68}{.75} & \civ{.92}{.91}{.93} & .715 \\
AnyPPG & -- & -- & \civ{.76}{.74}{.78} & \civ{.69}{.68}{.70} & \civ{\gbest{.77}}{.74}{.80} & \civ{\gbest{1.00}}{1.00}{1.00} & .804 \\
SIGMA-PPG & -- & -- & \civ{.66}{.63}{.68} & \civ{.59}{.58}{.59} & \civ{.55}{.52}{.59} & \civ{.83}{.82}{.85} & .657 \\
Chronos & -- & -- & \civ{.72}{.70}{.75} & \civ{.63}{.62}{.64} & \civ{\gbest{.77}}{.74}{.80} & \civ{.97}{.96}{.98} & .773 \\
MOMENT & -- & -- & \civ{.72}{.70}{.74} & \civ{.61}{.60}{.62} & \civ{.70}{.66}{.73} & \civ{.97}{.97}{.98} & .751 \\
\bottomrule
\end{tabular}
\end{table}

We compare the four chunking variants of \S\ref{sec:setup}, pretrained on the
same data at matched boundary rates and evaluated after continued pretraining (Table~\ref{tab:arms-clinical}).
The variants differ by more than boundary placement. A1 uses a non-causal convolutional router, and C carries a
different selected objective (App.~\ref{app:variants}).
The A2--B contrast more directly isolates boundary-location supervision: both use the same router and objective configuration, differing in whether supervision specifies
where boundaries belong.

By $R^2$, A2 outperforms B on respiratory rate, systolic and
diastolic pressure, and oxygen saturation, and exceeds C on all six targets.
The ordering is not uniform across metrics. On heart rate
A2 has the highest error of the four variants, and on systolic
pressure C has the lowest.
C yields negative $R^2$ for diastolic and
mean pressure and the lowest $R^2$ on
respiratory rate and oxygen saturation.

The A2--B comparison extends to the two external cohorts. After continued pretraining A2 achieves lower blood-pressure
MAE than B in all twelve cohort--probe--target settings and
higher $R^2$ in eleven, with equal reported $R^2$ in the
remaining setting (Table~\ref{tab:probe-arms}). A1 achieves both
the higher $R^2$ and the lower MAE than A2 in five of the
twelve.

When a boundary must fall on the landmark's own token, A2's sub-beat boundaries match detected landmarks with F1 .82 before and .81 after continued pretraining, against .18 and .19 for a rate-matched grid. Table~\ref{tab:anchoring} counts a match anywhere within 100\,ms, where the grid already scores high, and A2's smaller advantage there after continued pretraining reflects a denser grid rather than a change in A2 (App.~\ref{app:ace-boundary}).

These results support boundary-location supervision within this
hierarchy. App.~\ref{app:qualitative} shows beat
representations, boundary placement and reconstruction before and after continued pretraining.

\subsection{Effect of pretraining objectives}
\label{sec:results-inversion}
\label{sec:results-geometry}

Table~\ref{tab:arms} compares waveform reconstruction and next-beat
prediction on four auxiliary benchmarks, using AUROC for the
first three tasks and macro-F1 for identification. Results use
one probe-training seed with 95\% intervals. Stanford atrial
fibrillation is the primary task criterion; the unweighted
four-task mean summarizes each configuration, and the configuration each variant uses in continued pretraining and later evaluations follows from the effects below.

Removing reconstruction reduces the four-task mean by $0.17$ for A2 and
$0.26$ for C, against $0.02$ for A1 and $0.05$ for B; the
smaller differences remain unresolved by this single-seed
evaluation. A2 declines across all four tasks, whereas C's
largest decline is in identification, $0.98$ to $0.53$. The
effect therefore varies across variants that share either
supervision or router architecture.

Removing next-beat prediction increases effective dimensionality
two- to fourfold in every variant and reduces adjacent-embedding
similarity where it was high (App.~\ref{app:geometry},
Table~\ref{tab:geometry}). It raises the four-task mean for A1,
A2, and B but lowers it for C. With a router, boundaries follow the content and reconstruction alone keeps each unit's content, whereas fixed-stride units do not follow the cardiac cycle and need next-beat prediction to organize the representation. We therefore retain reconstruction without next-beat prediction for A1, A2, and B, and both
objectives for C, with SIGReg active throughout, so that each variant is compared under the objectives that suit its boundary mechanism. Under these configurations, A2 has the highest four-task mean in Table~\ref{tab:arms}, and its $0.812$ is level with the best released encoder, AnyPPG at $0.804$, within the reported intervals. An encoder built for hour-long context thus also generalizes to short windows, wearable recordings and tasks other than vital signs. Because the configurations follow from these scores, the clinical cohorts of Table~\ref{tab:probe} provide the independent test.

We also observe, consistent with \citet{balestriero2024reconstruction}, that reconstruction quality does not order the configurations as downstream performance does. C under reconstruction alone has the lowest MSE, $0.0002$, but the third-lowest four-task mean, while the highest four-task mean, from A2, comes with an error more than twenty times larger (App.~\ref{app:geometry}).

\section{Limitations}
\label{sec:limitations}

Our evaluation is limited to PPG pretrained at a single center and from one device vendor; transfer to ECG,
to multimodal recordings and to broader acquisition conditions remains to be
evaluated. Boundary supervision relies on automatically detected landmarks, and
robustness to systematic detection errors is not established. Continued pretraining uses basic vital signs, leaving other targets and measurement
frequencies unexplored. Context-length evaluation is limited to two hours.

\section{Conclusion and future directions}
\label{sec:conclusion}

Physio-HNet brings physiological structure, continuous temporal context and vital-sign supervision into one framework for PPG representation learning that extends its context from seconds to hours:
chunking organizes local morphology, recurrent state carries context through the recording, and repeated vital-sign measurements supervise the representations along each recording. With 1.2 million parameters the self-supervised encoder is comparable to AnyPPG, the strongest existing PPG foundation model, and better than the others. Continued pretraining further improves blood-pressure estimation on external cohorts, and with its added layers and heads kept, estimation improves for most targets as context grows to two hours.
Future work could extend the hierarchy to ECG and arterial pressure using their own landmarks.

\subsection*{AI use statement}

We used generative AI tools for language polishing and editorial revisions,
including assistance with literature searches and reference checking. We have
reviewed all AI-assisted work. Every reference surfaced or checked this way was
verified by the authors against the published record, and every revised passage
was read against the results it reports. We take responsibility for the final
content of this work, including text, claims or artifacts produced with the aid
of generative AI.

\subsection*{Ethics statement}

This work uses retrospective, de-identified physiological recordings and the
routine vital signs charted alongside them. The ICU corpus
used for self-supervised pretraining is private. It was analysed under an
approved institutional review board protocol, it is not released with this paper
and cannot be redistributed. MIMIC-III \citep{johnson2016mimic}, MOVER
\citep{mover2023}, MC-MED \citep{mcmed2025} and the auxiliary benchmark datasets
are public and were used under their own credentialing requirements and data use
agreements. No re-identification of any participant was attempted, and what we
release, model weights and configuration files, carries no recordings and no
patient identifiers.

Physio-HNet is a research model. Its estimates of heart rate, oxygen saturation,
respiratory rate and arterial pressure are reported to characterise what the
representation carries, not as a substitute for a monitored measurement, and
nothing reported here is validated or intended for clinical decision-making or
for deployment as a medical device. Two limits bear on equitable use.
Photoplethysmography is sensitive to perfusion and to skin pigmentation, and the
cohorts used here carry no annotation that would let us measure how the
representation behaves across skin tone. And the pretraining corpus comes from a
single academic center, so the two external cohorts test transfer across care
settings rather than across health systems at large.
App.~\ref{app:baselines} records which targets are scarce or device-derived in
each cohort, including the two columns excluded from encoder comparisons.

\subsection*{Reproducibility statement}

Model architecture and training objectives are defined in \S\ref{sec:method},
the pretraining corpus and the continued-pretraining and evaluation cohorts in
\S\ref{sec:setup}, and the evaluation protocol in \S\ref{sec:results}. Component
and loss definitions appear in App.~\ref{app:components}, the four chunking variants and their objective weights in App.~\ref{app:variants},
architecture sizes and the optimisation schedule in App.~\ref{app:arch},
landmark supervision in App.~\ref{app:fiducials}, the continued pretraining
with its targets and measurements in App.~\ref{app:readout}, the context-length experiment in
App.~\ref{app:context}, and the external comparison protocol, under which every
encoder is run without exception, in App.~\ref{app:baselines}. The pretraining
and continued-pretraining configurations are frozen files, reported there in
full down to every loss weight.

We will release the training side of the model, namely the encoder implementation, the
two training stages, the configuration of every variant reported here, and the checkpoints before and after continued pretraining. Evaluation code is not part of
that release; the protocol under which every encoder is run is specified in
App.~\ref{app:baselines}. The pretraining recordings are private and cannot be
redistributed, while continued pretraining and every evaluation in this
paper run on public data.

\bibliography{physio_hnet}
\bibliographystyle{iclr2027_conference}

\clearpage %
\appendix
\section*{Appendix overview}
Physio-HNet combines three contributions that are designed to work together, \protect\ding{182}~cardiac-cycle chunking, \protect\ding{183}~continuous long-context modeling and \protect\ding{184}~continued pretraining with vital-sign supervision. Chunking compresses the waveform into one embedding per cardiac cycle, so the recurrent state is updated about fifteen times less often than at the token rate and can carry context over hours. This long context lets continued pretraining supervise each two-hour recording with the vital signs measured along it, each from the state that has read the recording up to that measurement. Continued pretraining in turn updates the whole encoder, including the routers that place the boundaries, so it also acts on the units that chunking forms (App.~\ref{app:anchoring-effect}). The marks \protect\ding{182} to \protect\ding{184} in the table show which contribution each appendix supports.

The appendix follows the order of the paper in three parts. App.~\ref{app:terms} to~\ref{app:framing} are background. They give the terms, the related work beyond \S\ref{sec:related} and a discussion of why the pretraining recipe takes its form for waveforms. App.~\ref{app:method} specifies the method, from the components and losses to the landmark targets, the architecture and the settings of continued pretraining. App.~\ref{app:baselines} to~\ref{app:arms} support the experiments. App.~\ref{app:baselines} gives the protocol of the external comparison in \S\ref{sec:results-external} and tests whether the differences between Physio-HNet and AnyPPG are significant. App.~\ref{app:longcontext} collects the experiments on long context in \S\ref{sec:results-context}. App.~\ref{app:arms} follows the four chunking variants through \S\ref{sec:results-boundary} and \S\ref{sec:results-inversion}, from their definitions and transfer to their geometry under each objective, their changes under continued pretraining and examples. The table lists each appendix and subsection with the main-text sections it supports.

{\small\noindent\begin{tabular}{@{}p{0.05\linewidth}>{\raggedright\arraybackslash}p{0.05\linewidth}>{\raggedright\arraybackslash}p{0.55\linewidth}>{\raggedright\arraybackslash}p{0.24\linewidth}@{}}
\toprule
\textbf{App.} & & \textbf{Contents} & \textbf{Supports} \\
\midrule
\multicolumn{4}{@{}l}{\emph{Background}} \\
\ref{app:terms} &  & Terms used throughout the paper. & All sections \\
\ref{app:related} &  & Related work beyond Sec.~\ref{sec:related}, grouped by the supervision each model family uses. & Sec.~\ref{sec:related} \\
\ref{app:framing} &  & Why the pretraining recipe takes its form for waveforms. It motivates the design and is not experimental evidence. & Sec.~\ref{sec:intro}, Sec.~\ref{sec:method} \\
\multicolumn{4}{@{}l}{\emph{Method and training}} \\
\ref{app:components} & \protect\ding{182}\protect\ding{183} & Components and losses, and how gradients flow in each training stage. & Sec.~\ref{sec:method} \\
\ref{app:fiducials} & \protect\ding{182} & Landmark detection, boundary targets and the signal quality index. & Sec.~\ref{sec:method-chunking} \\
\ref{app:arch} & \protect\ding{183} & Architecture sizes, parameter counts and training settings. & Sec.~\ref{sec:method}, Sec.~\ref{sec:setup} \\
\ref{app:readout} & \protect\ding{184} & MIMIC-III cohort, targets and settings of continued pretraining. & Sec.~\ref{sec:method-readout}, Sec.~\ref{sec:setup} \\
\multicolumn{4}{@{}l}{\emph{Experiments}} \\
\ref{app:baselines} & \protect\ding{184} & Released encoders, probe cohorts, the two probes and the significance of the differences from AnyPPG (Table~\ref{tab:boot}). & Sec.~\ref{sec:results-external}, Sec.~\ref{sec:results-inversion} \\
\ref{app:context} & \protect\ding{183} & Protocol and checks of the context-length experiment (Table~\ref{tab:context}). & Sec.~\ref{sec:results-context} \\
\ref{app:hypotension} & \protect\ding{183} & Task, cohort and probe of hypotension forecasting, and controls that separate the context carried by the encoder from the context read by the probe (Tables~\ref{tab:hypotension}, \ref{tab:hypo-controls} and~\ref{tab:hypo-paired}). & Sec.~\ref{sec:results-context} \\
\ref{app:runtime} & \protect\ding{183} & Runtime and memory of A2 and C (Table~\ref{tab:runtime}). & Sec.~\ref{sec:results-context} \\
\ref{app:variants} & \protect\ding{182} & The four chunking variants and their losses (Table~\ref{tab:arms-spec}). & Sec.~\ref{sec:setup}, Sec.~\ref{sec:results-boundary} \\
\ref{app:variants-transfer} & \protect\ding{182}\protect\ding{184} & Transfer of the variants, the controls of continued pretraining and a flat model of the same size (Tables~\ref{tab:probe-arms} and~\ref{tab:arms-cp}). & Sec.~\ref{sec:results-external}, Sec.~\ref{sec:results-boundary} \\
\ref{app:geometry} &  & Reconstruction and geometry of each variant under each objective (Table~\ref{tab:geometry}). & Sec.~\ref{sec:results-inversion} \\
\ref{app:anchoring-effect} & \protect\ding{182}\protect\ding{184} & Boundary accuracy, reconstruction and geometry before and after continued pretraining (Table~\ref{tab:anchoring}, Figure~\ref{fig:traj-stats}). & Sec.~\ref{sec:results-external}, Sec.~\ref{sec:results-boundary} \\
\ref{app:qualitative} & \protect\ding{182}\protect\ding{184} & Per-window examples of beat trajectories, boundaries and reconstruction (Figures~\ref{fig:traj-grid-a} to~\ref{fig:wave-c}). & Sec.~\ref{sec:results-boundary}, App.~\ref{app:anchoring-effect} \\
\bottomrule
\end{tabular}\par}

\clearpage
\section{Terms}\label{app:discussion}\label{app:terms}

The terms below are used throughout the paper.

{\small\noindent\begin{tabular}{@{}p{0.25\linewidth}p{0.71\linewidth}@{}}
\toprule
\textbf{Term} & \textbf{Meaning} \\
\midrule
\multicolumn{2}{@{}l}{\emph{Model and training}} \\
Physio-HNet & The proposed encoder, trained as configuration A2. \\
Continued pretraining & The second training stage, on MIMIC-III in two-hour windows, which adds vital-sign supervision. The supervision heads are discarded afterwards. \\
SSL, + vitals & Table labels for an encoder after self-supervised pretraining and after continued pretraining. \\
\midrule
\multicolumn{2}{@{}l}{\emph{Levels and representations}} \\
K0, sub-beat level & Chunks whose boundaries are placed at detected landmarks (pulse foot, systolic peak, dicrotic notch), about 3.7 per second. \\
K1, beat level & One chunk per cardiac cycle, about 1.3 per second. \\
Chunk embedding $z_k$ & The encoder state at the last position of chunk $k$. \\
Beat embedding $\bemb_i$ & The representation of beat $i$ produced by the beat backbone, used by the frozen probes. \\
Readout level & A level added during continued pretraining whose chunks end at vital-sign measurement times. With the supervision heads it forms the clinical readout. \\
Router & The module that scores adjacent encoder states to place chunk boundaries. \\
\midrule
\multicolumn{2}{@{}l}{\emph{Chunking variants}} \\
A1 & Convolutional router that sees $\pm7$ tokens and is therefore non-causal, trained with landmark labels. \\
A2 & Pairwise cosine router with landmark supervision at K0 and cycle supervision at K1. This is the proposed model. \\
B & The same router as A2 without boundary-location supervision, trained only with a symmetric margin and a rate term. \\
C & Fixed-stride chunking at each window's landmark and beat rates. \\
\midrule
\multicolumn{2}{@{}l}{\emph{Objectives}} \\
Recall (table label) & Reconstruction of the last 0.5\,s of waveform at each token, scored by MSE and correlation. \\
\midrule
\multicolumn{2}{@{}l}{\emph{Time spans}} \\
Window & The stretch of recording fed to an encoder at once, five minutes in pretraining, two hours in continued pretraining, or a released encoder's native input. Physio-HNet uses windows only in training. \\
Stream & In pretraining, up to five consecutive five-minute windows from one encounter, with the recurrent state carried between them. At inference, the whole recording. \\
Context length $C$ & How much recording before time $T$ the representation draws on. For a fixed-window model it is the window. For Physio-HNet it is all recording before $T$ in the encounter, since the state runs forward without windows; in the context-length experiment of App.~\ref{app:context} the state is set to zero $C$ before $T$. \\
Measurement time $T$ & The time at which a vital sign is charted, about every 60\,s. \\
\midrule
\multicolumn{2}{@{}l}{\emph{Evaluation}} \\
Static, recurrent probe & A two-layer network over the 60\,s bins of the last 240\,s, or a single-layer LSTM over the bins, trained on frozen embeddings. \\
Four-task mean & The mean score over the WESAD, Stanford AF, Pulse Transit Time PPG and Real-World PPG tasks. \\
Boundary accuracy & Boundary F1 against detected landmarks minus the F1 of a rate-matched grid. \\
Rate-matched grid & Uniformly spaced boundaries, as many as the variant places in the same window, averaged over eight phases. \\
Same-token match & A boundary counts as matching a landmark only if it falls on the landmark's own token (50\,ms). \\
\bottomrule
\end{tabular}\par}

\section{Positioning and extended related work}\label{app:related}

This appendix extends the related work of \S\ref{sec:related}.

Approaches to physiological representation learning differ in the supervision
they use to bridge the gap between a waveform measurement and the physiological
state it reflects
\citep{hamalainen1993meg,gulrajani1998forward,akselrod1981power,taskforce1996hrv,rubanova2019latent}.
General time-series foundation models \citep{ansari2024chronos,das2024timesfm}
do not face that gap, since the observed series is itself the forecasting
target, which is why a waveform model cannot simply inherit their recipe. The
families below are grouped by the supervision they draw on.

\textbf{Tokenization in waveform foundation models.}
Released PPG foundation models (PaPaGei \citep{pillai2025papagei}, Pulse-PPG
\citep{pulseppg2025}, AnyPPG \citep{anyppg2026}, SIGMA-PPG
\citep{sigmappg2026}, and generative models such as GPT-PPG
\citep{gptppg2025}) and single-lead ECG models (ECGFounder
\citep{ecgfounder2025}, HeartGPT \citep{heartgpt2024}) are pretrained on
fixed-length windows on the order of seconds to minutes, either fed to a
convolutional encoder or split into fixed patches. Either way the grid is
fixed with respect to the signal and slices through the cardiac cycle at
arbitrary phase, so the semantic unit, the beat, is split across the units
the model encodes, and downstream consumers inherit window-level embeddings
rather than physiological objects. Windows are also encoded independently. None of these models carries state from one window to the next, so context
does not accumulate across a recording even where the encoder itself accepts
inputs of other lengths, and inference remains a batch operation over
windows. This is a structural mismatch with monitoring, where the value of
the signal accumulates over hours. Our encoder replaces the grid with dynamic chunking
at physiological units and carries recurrent state across an unbounded
stream (\S\ref{sec:method-encoder}).

\textbf{Objectives of waveform foundation models.}
The dominant pretraining objectives are contrastive. Views of the same
participant or window are pulled together under augmentation- and
subject-level invariances. Such invariances can be undesirable for
monitoring when they suppress changes within a recording that downstream tasks
need to preserve. Generative and masked alternatives model the raw waveform, whose energy is dominated by
baseline wander and amplitude nuisance rather than by the latent state
(\S\ref{sec:related}). Neither family measures retention directly. These objectives encourage the
representation to keep what their own training target needs, which does not
guarantee that the information a downstream clinical task needs is preserved,
yet pretraining loss is commonly used for optimization, checkpoint selection,
and scaling comparisons. A recent third family applies joint-embedding prediction. CardioState-JEPA \citep{shafiq2026cardiostate} predicts masked cardiac
states across ECG, PPG, and PCG in a shared token space, using a learned
delay aligner to place all modalities on a common cardiac clock. We share
the latent-prediction principle (our next-beat objective is likewise a
joint-embedding prediction) but apply it on a semantically chunked, streaming hierarchy rather than a
masked fixed-token grid; and we note that the electro-mechanical delay such
alignment removes is itself a hemodynamic biomarker (pulse-transit timing),
so a shared cardiac clock is not an information-free coordinate change.
We evaluate waveform reconstruction through the chunk bottleneck and latent
next-beat prediction within the same hierarchy; A2 retains reconstruction and collapse regularization and omits next-beat
prediction (\S\ref{sec:results-inversion}).

\textbf{Dynamic chunking.}
H-Net \citep{hwang2025hnet} showed that tokenization can be learned inside the
model, with cosine-similarity routing discovering byte-level chunks end-to-end
for language modeling. The difference that matters here is what each modality already provides. Text
has no comparable event detector, so H-Net's routers are trained without
boundary supervision; a physiological waveform comes with reliable detectors at
its fine scales, so our routers receive boundary supervision from automatically
detected landmarks and cardiac-cycle structure, and B, whose router is trained without it, serves as the comparison (\S\ref{sec:results-boundary}). Sections~\ref{sec:method-encoder}
to~\ref{sec:method-readout} describe how the operations are adapted for a
causal physiological stream.

\textbf{Latent-state views of biosignals.}
That biosignals are observations of a hidden dynamical system is an old and
well-supported position, reflected in the inverse-problem formulation of MEG/EEG
\citep{hamalainen1993meg} and of body-surface ECG
\citep{gulrajani1998forward}, heart-rate variability as a quantitative
probe of autonomic control \citep{akselrod1981power,taskforce1996hrv}, and
latent-ODE models for irregular clinical series \citep{rubanova2019latent}.
General time-series FMs \citep{ansari2024chronos,das2024timesfm} are in a different position. Their input series is itself the quantity to be forecast, whereas a waveform is a proxy whose
targets are measured by \emph{other} instruments. Our contribution is to
build the training recipe (units, objectives, labels, and causal streaming deployment) around these properties rather than to restate them.

\protect\textbf{Beat-level units and state-space models.} Two ECG models move toward physiological units, and they form them differently. HeartLang treats heartbeats as words and rhythms as sentences, and builds both with a QRS-based tokenizer applied to the raw signal before training and again downstream, so its boundaries are not learned by the model \citep{jin2025heartlang}. MELP aligns ECG with clinical text at the token, beat and rhythm levels \citep{wang2025melp}. It has no explicit boundaries and pools each 10\,s ECG into a fixed number of beat-level tokens with learnable attention queries, whatever the heart rate, so these tokens need not correspond to heartbeats. Physio-HNet learns where to cut from its encoder states, uses a detector only to supply training targets, and carries recurrent state forward through the recording. The boundary losses update the same states that become the unit representations, so learning where to cut also shapes what each unit represents. The comparison of the chunking variants tests this. A2 and B share the router and differ only in boundary supervision, and A2 transfers better (\S\ref{sec:results-boundary}). A1 places more accurate boundaries with a separate convolutional router, yet has a lower mean on the four auxiliary benchmarks (App.~\ref{app:ace-boundary}). State-space models have been used for 12-lead ECG classification with contrastive pretraining \citep{mehari2023ssm}, for self-supervised representation learning from single-lead ECG recorded in daily life \citep{avramidis2023wildecg}, and, in Mamba-based form, for efficient ECG classification \citep{qiang2024ecgmamba}. Long contexts appear when the input is condensed first. AF-Mamba, for example, models one-hour sequences of RR intervals to predict the onset of atrial fibrillation \citep{lee2026afmamba}, and UNIPHY+Lab runs a Mamba model over PPG windows encoded by a pretrained transformer to estimate laboratory values \citep{wang2025uniphylab}. Physio-HNet places the state-space recurrence inside a cardiac-cycle hierarchy over the raw waveform, so the units it carries over hours are learned rather than fixed windows or derived intervals.

\section{Discussion of the pretraining recipe for waveforms}\label{app:framing}

The main text states the premise in a paragraph; this appendix gives the argument
behind it. It has four parts, covering what the other foundation-model domains hand the
model without being asked, what a physiological waveform is as an object of
inference, the design principles that follow, and why existing waveform models
succeed anyway.

\textbf{What the other domains provide.}
Language, vision and protein modelling share three properties that a
physiological waveform does not. The unit is given, whether a token, a pixel patch or an amino acid. The freely available self-supervised target is informative, since the next word carries information and the next residue constrains structure. And the signal
is itself the object of interest. Text is the medium of thought, an image is what the world looks like, and a sequence is what folds.
Table~\ref{tab:framing-contrast} sets the properties side by side.
A PPG or ECG trace has none of the three. Its nearest candidate unit, the beat,
is ill-defined under arrhythmia and artifact and has to be detected; its next
sample is closely determined by the last few, so next-sample prediction is near
interpolation, while next-\emph{beat} prediction presupposes the detector; and
its information is concentrated at a handful of landmarks per cycle, spread over
timescales from milliseconds to days, and modulated by a device whose response is
neither known nor constant.

\begin{table}[h]
\centering\footnotesize\setlength{\tabcolsep}{3pt}
\caption{Qualitative comparison of language, vision, protein sequences and physiological waveforms as inputs for representation learning, in terms of the given representation unit, the freely available
self-supervised target, the timescales a task spans and the dependence on acquisition. The entries
locate the design problem and are not measurements.}
\label{tab:framing-contrast}
\begin{tabular}{@{}l p{1.9cm} p{1.9cm} p{2.1cm} p{3.9cm}@{}}
\toprule
& Language & Vision & Protein & PPG / ECG \\
\midrule
Given unit & word & none; objects emerge & residue & none; beat is inferred \\
Free label & next word & invented (mask) & next / masked residue & next sample highly predictable; next beat needs a detector \\
Information density & high & redundant & high & low; concentrated at landmarks \\
Timescales spanned & token--document & pixel--image & residue--fold & beat--days \\
Acquisition dependence & none & camera, lighting & none & sensor, contact, filter chain \\
Identity in signal & n/a & a feature & n/a & a feature, but of the projection \\
Object of interest & the text & the image & the fold & a physiological state measured indirectly \\
\bottomrule
\end{tabular}
\end{table}

\textbf{A waveform is an inverse problem.}
The last row is the one that matters. A PPG or ECG trace is rarely what one wants
to know. It is a noisy, low-bandwidth, device-distorted projection of the
cardiovascular, autonomic and respiratory control loops
\citep{guyton1972circulation,akselrod1981power,taskforce1996hrv}, modulated by
posture, movement, sleep, drugs and disease. Heart rate and its variability are
statistics of a latent rhythm generator; an arrhythmia is a state of the
conduction system; blood pressure is haemodynamic state projected through PPG
morphology. In each case the reference measurement comes from a separate
instrument, an arterial line, a polysomnograph, an echocardiogram, and the model
is asked to invert a poorly characterised, time-varying observation operator,
the structure the biomagnetic and electrocardiographic inverse problems also have
\citep{hamalainen1993meg,gulrajani1998forward}. The other domains are not posed this way. Language predicts text from text, vision labels what is in the image,
and protein models map a sequence to the structure it causes.

Three consequences follow, and they are the reasons for the design rather than
results of it. Modelling the next sample of the waveform models the projection rather than the source, so a loss on the waveform need not track the
quality of the state estimate; the differing reconstruction and downstream
rankings in \S\ref{sec:results-inversion} are consistent with this, but do not
establish the mechanism. Evaluation should therefore reference a separate
measurement of the latent state rather than a reconstruction or prediction score
on the waveform itself. And subject identity is carried by the projection as much
as by the source, so the identity task in Table~\ref{tab:arms} measures how much
individuating detail survives the chunk bottleneck rather than how well the
latent state is estimated.

\textbf{Design principles.}
These considerations motivate a hierarchical architecture whose unit boundaries
are placed where the physiology places them, which learns waveform structure and longer-timescale state at different levels, and which is trained over spans long
enough to contain the state it is meant to recover. Where external supervision is
used, routine vital signs reference the latent state more directly than labels derived from the waveform itself do. Physio-HNet instantiates these choices with landmark-placed units
(\S\ref{sec:method-chunking}), a beat-level state carried across the recording
(\S\ref{sec:method-encoder}), reconstruction across a span as the pretraining objective
(\S\ref{sec:method-objectives}), and continued pretraining
with the self-supervised terms retained (\S\ref{sec:method-readout}). Whether
each choice is necessary is not established here; the experiments compare
alternatives for boundary placement and for the objective, and do not vary the
remaining choices.

\textbf{Relation to existing waveform models.}
The recipe imported from language and vision
\citep{gptppg2025,pulseppg2025,anyppg2026,sigmappg2026} produces useful models,
for reasons that should be stated. The projection is systematic rather than random. Electrical conduction and optical absorption are physics, so waveform morphology correlates with latent state and a model of the waveform acquires some
state as a side effect. Many clinically useful tasks are waveform-level tasks,
beat detection and rhythm classification among them, and for these a waveform objective is matched to the target. Scale compensates in part for architectural
mismatch, and covers rare morphologies. And transfer holds while the observation
operator is approximately constant, which standardised acquisition often provides
inside one setting. The limits we expect are where these stop, namely tasks that require
inverting the projection, settings where the operator changes, and timescales
longer than a window. Those are what \S\S\ref{sec:results-external}--%
\ref{sec:results-context} are chosen to probe.

\section{Method and training details}\label{app:method}

This appendix specifies the method. App.~\ref{app:components} defines its components and losses, App.~\ref{app:fiducials} describes how the landmark targets are obtained, App.~\ref{app:arch} gives the architecture and training settings, and App.~\ref{app:readout} gives the data and settings of continued pretraining.

\subsection{Components of Physio-HNet}
\label{app:components}

This subsection specifies the components of Physio-HNet and their
behavior during self-supervised pretraining and continued pretraining. Controlled boundary variants are described
in App.~\ref{app:variants}; architecture settings and optimization
details are provided in App.~\ref{app:arch}.

\paragraph{Input and temporal encoding.}
PPG sampled at 40\,Hz is clipped and normalized using fixed
dataset-level statistics:
\begin{equation}
x'_n =
\frac{\operatorname{clip}(x_n,0,x_{\max})-\mu}{\sigma},
\end{equation}
where $x_{\max}$ is a fixed clipping bound set during preprocessing. The statistics are shared across processing
windows rather than re-estimated within each window, preserving
a consistent input scale when recurrent states are carried
forward. Every two non-overlapping samples are linearly projected
into one token, giving a token rate of 20\,Hz.

Time features are added before the K0 encoder, the K1 encoder and the beat backbone. They encode temporal position and the interval since the preceding embedding, because chunking spaces sub-beats and beats irregularly. Their projection is
zero-initialized, so these features initially contribute zero
to the encoder inputs. The decoder uses within-chunk
position features, defined below, without adding the
encoder-path time embeddings.

\paragraph{Causal encoding and state propagation.}
Each encoder stack uses causal Mamba-2 blocks modified to accept
an initial recurrent state and return the updated state during
multi-token forward passes. Writing $\lvin_t^{(\ell)}$ for the
input at level $\ell$, the encoder produces
\begin{equation}
\ctok_t^{(\ell)}
=
\mathcal{E}_{\ell}\big(\lvin_{\leq t}^{(\ell)}\big),
\end{equation}
with context from preceding windows supplied through the carried
state. K0 processes tokens, K1 processes sub-beat units, and the
beat backbone processes the resulting beat-level sequence to
produce $\{\bemb_i\}$.

Within a stream, up to five consecutive five-minute windows of one encounter's waveform recording, states are carried between windows and detached at window boundaries. Each stream starts with reset states. Consequently, the
backpropagation span is bounded by the processing window,
whereas the forward state can incorporate preceding windows.
The stream construction is specified in App.~\ref{app:arch}.

\paragraph{Pairwise boundary router.}
For either compression level, the router scores adjacent
encoder states:
\begin{equation}
p_t =
\operatorname{clamp}\!\left(
\tfrac{1}{2}
\left[1-\cos(W_q\ctok_{t-1},\,W_k\ctok_t)\right],
0,1\right),
\qquad
b_t=\mathbb{1}_{\{p_t>1/2\}},
\end{equation}
where $W_q$ and $W_k$ are learned linear projections initialized
to the identity, and $p_1=1$ by convention. Beyond these
projections, the router has no separate scoring network or additional
temporal receptive field. Boundary losses therefore supervise
the encoder representations as well as the router projections.
The reported configuration caps K0 boundary counts at 3000
per sequence, compared with approximately 1100 boundaries
in a typical five-minute window.

\paragraph{Chunk-end selection and window boundaries.}
Let $t_1<\cdots<t_K$ denote chunk endpoints and set $t_0=0$.
Chunk $k$ contains positions $t_{k-1}+1,\ldots,t_k$ and passes
one state to the next level:
\begin{equation}
z_k=\ctok_{t_k}.
\end{equation}
This differs from the start-of-chunk convention of
\citet{hwang2025hnet}. The selected state has processed all
inputs in the chunk and may also contain earlier context.
Its timestamp is the time at which the chunk closes; no pooling
is applied.

At both K0 and K1, the final valid position of a processing
window is included as an endpoint, closing any trailing chunk.
Thus, a cardiac cycle crossing a window boundary can produce
separate units on either side. Padding beyond the valid prefix
is masked. Chunk boundaries are local to each processing window,
while recurrent states can cross the window boundary.

\paragraph{Sub-beat boundary supervision.}
An offline detector supplies pulse feet, systolic peaks, and
dicrotic notches as K0 targets. Let $\mathcal{P}$ denote detected
landmark positions and $\mathcal{N}(i)$ the valid non-landmark
positions within $\pm0.5$\,s of landmark $i$. A ranking loss
with margin $m=0.15$ encourages each landmark score to exceed
nearby non-landmark scores:
\begin{equation}
\loss{rank}
=
\left\langle
  \left\langle
    \max\big(0,m-(p_i-p_j)\big)
  \right\rangle_{j\in\mathcal{N}(i)}
\right\rangle_{i\in\mathcal{P}}.
\end{equation}
The loss first averages over valid negatives for each landmark,
then over landmarks, giving landmarks equal weight regardless
of their valid neighborhood sizes.

A separate threshold loss calibrates scores around the operating
point:
\begin{equation}
\loss{thr}
=
\left\langle\max(0,\tfrac12+m-p_i)\right\rangle_{i\in\mathcal{P}}
+
\left\langle\max(0,p_j-\tfrac12+m)\right\rangle_{j\in\mathcal{Q}},
\end{equation}
where $\mathcal{Q}$ contains valid negative positions. Positive
and negative terms are averaged separately. Missing detections
are masked rather than imputed; detector and mask construction
are described in App.~\ref{app:fiducials}.

A rate term controls boundary counts. Let $F$ be the fraction
of valid positions selected as boundaries, $G$ the mean
boundary probability, and $\tau$ the target boundary fraction
derived from the window's detected landmarks. With $N=1/\tau$,
\begin{equation}
\loss{rate}
=
\frac{N}{N-1}
\left[(1-F)(1-G)+FG(N-1)\right],
\end{equation}
averaged across the batch.

\paragraph{Beat-level boundary supervision.}
At K1, detected cardiac cycles provide grouping constraints
without prescribing which landmark must terminate a beat.
Let $\gamma(k)$ identify the cardiac cycle containing sub-beat
unit $k$. Its position within the cycle, counted in sub-beat units from the start of the cycle, is $o(k)\in\{0,1,2,3\}$, with later positions merged into 3. The objectives encourage one boundary per cycle, always at the same sub-beat boundary:
\begin{equation}
\loss{one}
=
\left\langle
\left(\sum_{k:\gamma(k)=c}p_k-1\right)^2
\right\rangle_c,
\qquad
\loss{cons}=1-\sum_{o=0}^{3}q_o^2,
\end{equation}
where
\begin{equation}
q_o =
\frac{\sum_{k:o(k)=o}p_k}{\sum_k p_k}.
\end{equation}
A threshold term uses each cycle's highest-scoring position as
its positive, and a rate term controls the boundary count.
No objective enforces equal durations between successive
boundaries, allowing beat-to-beat timing variability.

\paragraph{Training-only decoder.}
The decoder maps beat embeddings back to sub-beat positions
and then to tokens. At either level, let $k(t)$ identify the
chunk containing position $t$, $f_t$ and $g_t$ be its distances
from the chunk start and end, and $r_t\in[0,1]$ its relative
position. Dechunking broadcasts the chunk embedding and adds
within-chunk position features:
\begin{align}
v_t
&=
z_{k(t)}
+\operatorname{MLP}
\big([r_t,\log(1+f_t),\log(1+g_t)]\big),\\
\tilde v_t
&=
v_t+\operatorname{DWConv}^{5}_{\mathrm{centered}}(v)_t,\\
(a_t,c_t)
&=W_{\mathrm{in}}\tilde v_t,
\qquad
\hat v_t=W_{\mathrm{out}}\big(a_t\odot\sigma(c_t)\big).
\end{align}
An anti-causal Mamba-2 decoder then processes the dechunked sequence:
\begin{equation}
\operatorname{Dec}_{\mathrm{rev}}(\hat v)
=
\operatorname{flip}
\left(\operatorname{Dec}(\operatorname{flip}(\hat v))\right).
\end{equation}
Reversal is restricted to each row's valid prefix. The two
decoder stacks have independent weights; between decoder levels, width reduction takes the leading coordinates rather
than applying a learned projection.

The centered convolution can mix neighboring chunk embeddings, and reverse-time decoding can use later ones to reconstruct
an earlier position. Neither operation supplies future inputs
to the causal encoder. No encoder skip connection bypasses
the compression bottlenecks. The entire decoder is
discarded at inference; the rationale for anti-causal decoding
is discussed in App.~\ref{app:arch}.

\paragraph{Waveform reconstruction objectives.}
A shared linear head predicts the raw 0.5\,s of waveform $w_t\in\mathbb{R}^{20}$ ending at token $t$. Unlike the non-overlapping input tokens, these targets overlap. With $m_t$ indicating valid reconstruction positions,
\begin{equation}
\loss{recall}
=
\frac{\sum_t m_t\|\hat w_t-w_t\|_2^2}
     {20\sum_t m_t},
\qquad
\loss{corr}
=
\frac{\sum_t m_t[1-\rho(\hat w_t,w_t)]}
     {\sum_t m_t}.
\end{equation}
Pearson correlation is computed separately within each $w_t$ before masked averaging. It measures
morphological agreement independently of the positive amplitude scale and offset of $w_t$.

\paragraph{Latent prediction and collapse regularization.}
The optional next-beat objective predicts the next beat embedding from the current one:
\begin{equation}
\loss{nbp}
=
\left\langle
1-\cos\big(\psi(\bemb_i),\,\sg[\bemb_{i+1}]\big)
\right\rangle_i,
\end{equation}
over valid adjacent beat pairs. The predictor $\psi$ is a
two-layer network with a GELU nonlinearity, and $\sg$ denotes
stop-gradient.

SIGReg \citep{balestriero2025lejepa} separately regularizes
the beat embeddings against collapse. Embeddings are centered
and projected onto random directions, and the projected
distributions are compared with a standard normal using an
Epps--Pulley statistic. This regularizer remains active when
next-beat prediction is omitted.

\paragraph{Combined pretraining objective.}
For A2,
\begin{equation}
\mathcal{L}_{\mathrm{SSL}}
=
\loss{recall}
+0.3\,\loss{corr}
+\loss{SIGReg}
+\mathcal{L}_{\mathrm{boundary}},
\end{equation}
where
\begin{align}
\mathcal{L}_{\mathrm{boundary}}
={}&
\loss{rank}^{\mathrm{K0}}
+0.5\,\loss{thr}^{\mathrm{K0}}
+\loss{rate}^{\mathrm{K0}}\\
&+
\loss{one}^{\mathrm{K1}}
+\loss{cons}^{\mathrm{K1}}
+0.5\,\loss{thr}^{\mathrm{K1}}
+\loss{rate}^{\mathrm{K1}}.
\end{align}
The next-beat weight is zero for A2.
Objective ablations introduce $\loss{nbp}$ with weight one
and remove the corresponding reconstruction terms when
evaluating prediction alone
(\S\ref{sec:results-inversion}).

\paragraph{Gradient paths across training stages.}
During self-supervised pretraining, chunk selection is discrete and
the dechunking operations consume boundary indices and chunk
lengths without a differentiable routing path. Representation
losses therefore do not directly update $W_q$ and $W_k$.
Boundary losses update both these projections and their input
encoder states; representation losses also update the encoder
through selected chunk states.

During continued pretraining, the entire
encoder, routers, decoder, and added readout level remain
trainable. At both K0 and K1, each selected chunk state is
multiplied by its boundary probability through a straight-through
estimator:
\begin{equation}
z_k \leftarrow z_k\,\operatorname{ste}(p_{t_k}),
\qquad
\operatorname{ste}(p)=1+p-\sg[p].
\end{equation}
The estimator has forward value one and backward derivative
$\partial\operatorname{ste}(p)/\partial p=1$. Thus, this operation
leaves the chunk embeddings unchanged in the forward pass while allowing the
clinical loss to update $W_q$ and $W_k$ through the selected
boundary probabilities. Each probability is obtained from the
same chunk selection that produces its corresponding state,
ensuring their alignment.

The retained self-supervised objectives regularize continued pretraining:
\begin{equation}
\mathcal{L}_{\mathrm{cont}}
=
\loss{clinical}+0.1\,\mathcal{L}_{\mathrm{SSL}}.
\end{equation}
Clinical readout construction and target normalization are
described in App.~\ref{app:readout}.

\subsection{Landmark supervision details}\label{app:fiducials}

This subsection describes how the landmark targets that supervise sub-beat boundaries (\S\ref{sec:method-chunking}) are obtained. The supervised variants of App.~\ref{app:variants} use them.

The landmarks come from a derivative-based detector run offline over the
pretraining corpus, which returns the pulse foot, the systolic peak and the
dicrotic notch of each detected cycle; it is not the pyPPG toolbox, which we
cite for the definitions of the landmarks themselves. The cardiac period is
taken from the spectral peak between 0.5 and 4\,Hz. Feet and systolic peaks are
found by peak detection against a fraction of the local dynamic range, and the
notch as the first local maximum of the smoothed first derivative on the
downslope, between 10 and 75\% of the cycle.

Over the pretraining corpus the detector returns about 3.7 sub-beat and 1.3
beat boundaries per second, and these are the rates the boundary terms of every variant are matched to. For each window the detector also returns a signal quality index (SQI) between 0 and 1, the share of in-band spectral power at the dominant heart-rate peak multiplied by how closely the number of detected systolic peaks matches the number expected at that rate.

No manual review is applied. Positions the detector does not return are masked
rather than imputed, so a cycle whose notch is not found contributes its other
two landmarks and nothing at the missing position, and a window the detector
fails on contributes no boundary supervision at all while still contributing to
the reconstruction terms. That happens on $1.48\%$ of windows, which stay in
training with their boundary targets empty. Of the detected cycles $85.2\%$ carry
all three landmarks; the per-window notch detection rate has median $0.94$ and
falls below one half on $8.0\%$ of windows, and masking the missing notches
removes $5.2\%$ of token positions from the boundary losses.

Negatives for the ranking term are the non-landmark tokens within ten tokens of
a landmark, half a second at the token rate, and the ranking margin is $0.15$.
The rate term takes its target from the window's own landmark count rather than
from a global constant, so a window recorded at a faster heart rate is asked for
proportionally more boundaries and the variants remain rate-matched window by window
rather than on average.

Beat-level supervision uses no landmark identity. The terms ask for one boundary
per detected cardiac cycle and for it to coincide with the same sub-beat boundary in every cycle, which leaves the choice of which landmark ends a beat to the model; the detector
supplies the cycles, not the answer. Successive beat intervals are not
regularized toward a constant duration, because beat-to-beat timing variability is
itself physiologically informative, and constraining the spacing would remove
the variation the beat representation should retain.

\subsection{Architecture and training details}\label{app:arch}

\textbf{Naming and widths.} Each encoder stack and router is named after the level it produces. The K0 encoder runs on tokens and feeds the K0
router; the K1 encoder runs on K0 embeddings (padded to
$d_1$) and feeds the K1 router; the beat backbone is a final causal stack on K1 embeddings. Of the 1.22\,M encoder parameters that pretraining updates, 1.14\,M are in the encoder stacks and the rest in the two routers ; the training-only decoder is a further 0.44\,M that
training uses and deployment discards, and A1's convolutional router (App.~\ref{app:components}) raises the encoder total to
1.71\,M. Each stack, namely the K0 encoder, the K1 encoder, the beat backbone and the two decoder stacks, has two Mamba-2 layers.

\paragraph{Pretraining streams and optimization.}
All four variants are trained for 400k optimization steps
with batch size 96, where the batch counts concurrent
streams rather than individual windows. Each stream
contains up to five consecutive five-minute windows
from one encounter. A window contains 6000 tokens,
approximately 1100 sub-beat units and 390 beat units. Recurrent states are carried between windows
within a stream, detached at window boundaries, and
reset when a new stream begins. One pass over the
corpus corresponds to approximately 2.8k optimization
steps. The corpus was recorded between 2010 and 2020, and
its 90/5/5 encounter-level split is drawn from a fixed seed.

Training uses AdamW with weight decay 0.01. After
1000 warmup steps, the learning rate follows a cosine
schedule from $5.196\times10^{-4}$ to one tenth of
that value. Gradient norms are clipped at 5.0, and
computation uses bfloat16. These optimization settings are shared across variants.

\paragraph{Shared representation settings.}
All variants use $d_0=64$ and $d_1=128$, two-sample input
tokens, chunk-end selection, and time encoding for tokens, sub-beats and beats.  Boundary-specific settings
are given in App.~\ref{app:variants}.

\paragraph{Objective settings.}
When waveform reconstruction is enabled, its MSE and correlation
weights are 1.0 and 0.3, respectively. Next-beat prediction
has weight 1.0 when enabled. SIGReg remains active in all
objective configurations, with weight 1.0, 256 projection
directions, 256 samples, and $\gamma=0.5$.
A2 omits next-beat prediction.
Objective definitions are provided in
App.~\ref{app:components}.

\textbf{Why the decoder runs anti-causally.} Causality at inference is a property of the encoder, which uses no future input whichever way the
decoder runs, and the decoder is discarded before inference; the direction is
therefore a choice about what the objective measures rather than a condition the
causal claim imposes. Under the chunk-end convention, dechunking already places $z_{k(t)}$ at $t$, and that chunk embedding was computed over an interval containing $t$, so neither direction has to reconstruct $t$ from chunk embeddings computed without it. What the
direction changes is which other chunk embeddings contribute. Embeddings of chunks that ended before $t$ were computed without it, and a causal decoder uses those; embeddings at positions $\geq t$ were each computed over an interval containing $t$, so an
anti-causal decoder reconstructs $t$ from representations that encoded it, which
is what the objective is meant to test. The centred depthwise convolution mixes a few
neighbouring positions either way. A bidirectional decoder measures a mixture of the two; it is harder to interpret, not inadmissible.

\textbf{Normalisation and state.} Input normalization applies fixed
dataset-level statistics (a global affine map). Per-window statistics would
inject discontinuities at window boundaries and break the recurrence that carries
state between windows; transferring to a new dataset re-estimates these statistics
from unlabelled data only. States are detached between windows (truncated
backpropagation through time) and reset only at stream starts.

\textbf{Time encoding.} Sinusoidal features of absolute time within the
stream and of the interval to the previous embedding are added to the token, sub-beat and beat embeddings before the stack that consumes them; the
projection is zero-initialised. This is an architectural component for irregular spacing and gaps, and we make no claim that it improves any
downstream measure.

\subsection{Continued pretraining details}\label{app:readout}

This subsection gives the data and settings of continued pretraining (\S\ref{sec:method-readout}), which every result after continued pretraining uses.

\paragraph{Continued-pretraining configuration.}
The reported MIMIC-III configuration uses two-hour waveform
windows, 62,324 for training, 12,062 for validation and 11,778
for test, and trains for 30 epochs with batch size 6.
Optimization uses AdamW with weight decay 0.01, constant
learning rates, and no warmup. Parameters of the pretrained encoder use $3\times10^{-5}$; all remaining
trainable parameters use $3\times10^{-4}$.
No additional parameter-name-based learning-rate groups
are applied.

The entire encoder, including the input projection,
K0 and K1 encoders, time embeddings, and routers,
remains trainable alongside the decoder and
added readout level. Routing uses the straight-through
path described in App.~\ref{app:components}.
The clinical objective is a per-target masked $L_1$
loss on normalized measurements. Retained self-supervised
objectives are weighted by $w_{\mathrm{ssl}}=0.1$, which scales
the balance the encoder was pretrained with rather than retuning it;
the boundary supervision of \S\ref{sec:method-chunking} is carried
unchanged into this stage. The readout hidden dimension is 128,
and each readout-level chunk ends at a measurement time (\S\ref{sec:method-readout}).
For the context-length experiment, the checkpoint
is selected by validation performance before
held-out evaluation.

\protect\textbf{Controls.} The two controls trained from scratch follow these settings from random initialization with the clinical objective, one alone and one with the boundary supervision kept. The flat model keeps the three Mamba-2 stacks of App.~\ref{app:arch} without the routers, so each stack runs on every 20\,Hz token, and it carries its state across windows as A2 does. It is pretrained on the same data with the same schedule. Since it forms no beats, its objective reconstructs each 0.5\,s unit from the state at the unit's last token, with the correlation term and the SIGReg regularizer of \S\ref{sec:method-objectives}. Its continued pretraining is the same as that of A2. For the probes, its token states are averaged over 1\,s, about 3,600 units per hour against about 4,100 beat units for A2. AnyPPG \emph{+ vitals} attaches the vital-sign heads directly to AnyPPG, which reads its own 10\,s windows of the same data, and follows the same schedule.

\begin{table}[t]
\centering
\small
\caption{Training hyperparameters and readout configuration for continued pretraining on MIMIC-III.}
\label{tab:clinical-hparams}
\begin{tabular}{ll}
\toprule
Setting & Value \\
\midrule
Optimizer & AdamW \\
Pretrained-encoder learning rate & $3\times10^{-5}$ \\
Remaining-parameter learning rate & $3\times10^{-4}$ \\
Learning-rate schedule & Constant \\
Warmup & None \\
Weight decay & 0.01 \\
Batch size & 6 \\
Training epochs & 30 \\
Waveform window & 2 hours \\
Self-supervised weight & 0.1 \\
Clinical objective & Per-target masked $L_1$ \\
Boundary supervision & As in pretraining \\
Readout hidden dimension & 128 \\
Readout chunk boundaries & Measurement times \\
Encoder parameters & All trainable \\
\bottomrule
\end{tabular}
\end{table}

\textbf{Scoring.} $R^2$ is computed over the scored readings of the cohort and
MAE is in the target's own unit. Targets are min--max normalised by a fixed physiological range per variable before a
masked $L_1$ loss over the observed readings; no target-specific loss weights
are applied, and errors are not rescaled by how widely a target varies.

\textbf{Cohort and preprocessing.} Splits are formed at the encounter level
and hold 3203, 656 and 663 encounters; 3140, 645 and 651 of them have waveform data and are the ones used, giving 62,324, 12,062 and 11,778
windows. A window is 240 consecutive 30\,s segments of 40\,Hz
photoplethysmogram, two hours in all, and windows do not overlap. Segments are
admitted whenever their timestamps strictly increase, so a window may span a
recording gap rather than being discarded for one. For 2231 records, the amplitudes in the data are divided by $4.0029$ to correct a gain difference. Waveform normalisation uses constants held
with the dataset, mean $0.4605$ and standard deviation $0.1467$ for this
channel, which replace the constants the pretrained encoder carries from its own
corpus ($4.4746$ and $1.3451$).

\protect\textbf{Targets and measurements.} The six targets are heart rate, oxygen saturation, respiratory rate and systolic, diastolic and mean arterial pressure.
Each is min-max scaled by a fixed physiological range, which is 40 to 300, 20 to 200 and 30 to 250\,mmHg for the three
pressures. The interval between measurements is 60.0\,s at every percentile from the fifth to the ninety-ninth, so nearly all readout-level chunks span one minute. Of the candidate measurements, 3475 fall inside a recording gap and have no waveform at the time they are charted, so they are not scored.

\section{External baseline protocol}\label{app:baselines}

This appendix gives the protocol of the external comparison in \S\ref{sec:results-external} and tests whether the differences between Physio-HNet and AnyPPG are significant.
\begin{table}[t]
\centering\small
\caption{Encoder parameter counts, native input window lengths and input waveform sampling rates
of the evaluated models. Each encoder receives the waveform resampled to the rate it was pretrained
for.}
\label{tab:cards}
\begin{tabular}{lccc}
\toprule
Model & params & context & input rate \\
\midrule
HeartGPT-PPG & 0.44\,M & 10\,s & 50\,Hz \\
\ours Physio-HNet & 1.2\,M & 2\,h & 40\,Hz \\
PaPaGei-S & 5.79\,M & 10\,s & 125\,Hz \\
AnyPPG & 4.04\,M & 10\,s & 125\,Hz \\
SIGMA-PPG & 28.2\,M & 240\,s & 50\,Hz \\
\bottomrule
\end{tabular}
\end{table}

\textbf{How the two cohorts' photoplethysmograms differ.} They are not the same
signal recorded in two places. Both reach us at 40\,Hz, from 125\,Hz in the
emergency department and 100\,Hz in the operating room. The emergency-department
monitor autoscales its PPG signal. Measured over 60 encounters, the pulse amplitude
spans $1.25\times$ from the tenth to the ninetieth percentile of encounters and
varies within an encounter with a coefficient of variation of $0.06$, and the
baseline sits within five counts of mid-scale for every encounter. The
operating-room data are not autoscaled and keep that variation, $8.4\times$
across encounters in its SIS subset and a coefficient of variation of
$0.19$. The two are filtered differently as well. Relative spectral power
between 10 and 15\,Hz is $8\times10^{-5}$ in the emergency department and
$1.2\times10^{-2}$ in the operating room, so the first is band-limited well
inside our sampling rate and the second is not. Whatever a representation
carries about pulse amplitude is therefore available in one cohort and largely
removed in the other, before any encoder is applied.

\textbf{Filtering applied by the data providers.} We add no signal-quality filter on any cohort,
but MC-MED is not released raw, because its authors remove any waveform segment whose
first difference is zero for ten seconds or longer, which drops detached probes
and flatlines before we see the data \citep{mcmed2025}. MOVER and the
pretraining corpus carry no such step.

\textbf{Probe cohorts.} The four public cohorts of \S\ref{sec:setup} are
WESAD \citep{schmidt2018wesad}, 15 subjects under the segmentation of the \citet{kataria2025generalist} benchmark;
Stanford wearable atrial fibrillation \citep{torres2020deepbeat}, 163 subjects
in 25\,s segments; Pulse Transit Time PPG \citep{mehrgardt2022ptt}, 22 subjects in 10\,s segments of sitting, walking and running; and Real-World PPG
\citep{siam2022realworld,siam2021ppgid}, 35 subjects in 6\,s segments under the
authors' own split. The first is scored on affective state, the second against
non-atrial-fibrillation, and the third on one activity against the other two, and the fourth on subject identity. Real-World PPG's validation split is re-drawn from its training
segments, because the released one duplicates them.

The two criteria of \S\ref{sec:results-inversion} play different roles. Atrial fibrillation is the primary task criterion. The four-task mean summarizes each configuration, and the configuration each variant uses in continued pretraining follows from the effects reported there. Neither selects a checkpoint.

\textbf{Models included.} The four released encoders, HeartGPT-PPG
\citep{heartgpt2024}, PaPaGei-S \citep{pillai2025papagei}, AnyPPG
\citep{anyppg2026} and SIGMA-PPG \citep{sigmappg2026}, span two orders of
magnitude in parameter count, from 0.44\,M to 28.2\,M
(Table~\ref{tab:cards}). The smallest, HeartGPT-PPG, is included as a lower reference for what a released PPG encoder recovers, not as a competitor. A fifth was
considered and excluded because the per-subject normalisation its inputs assume
was not released, so it cannot be run under a protocol shared with the others. Chronos \citep{ansari2024chronos} and MOMENT \citep{goswami2024moment} are general time-series models, applied as in \citet{pillai2025papagei}, kept frozen and read by the same probes. The handcrafted baseline computes the pyPPG biomarker set \citep{goda2024pyppg} on each 30\,s segment and pools it into the same 60\,s bins.

\protect\textbf{Significance of the differences.} Table~\ref{tab:boot} compares Physio-HNet with AnyPPG, the strongest released encoder, before and after continued pretraining, and with AnyPPG after continued pretraining (\S\ref{sec:results-external}). Patients are resampled 2{,}000 times, jointly across models, after averaging the five probe seeds. Each difference is computed on the measurements that all models share. Both models are scored on the same resampled patients, so the interval reflects the difference between the models rather than variation between patients. A difference is significant when its 95\% interval excludes zero.

\begin{table}[h]
\centering\tiny\setlength{\tabcolsep}{0.5pt}
\caption{Paired difference in $R^2$ with its patient-level 95\% interval, Physio-HNet minus AnyPPG. Each row names the Physio-HNet encoder and then the AnyPPG encoder, \emph{SSL} and \emph{+ vitals} meaning before and after continued pretraining and \emph{released} the encoder as released. Positive values mean that Physio-HNet is higher, bold marks intervals that exclude zero, and grey marks the columns excluded from encoder comparisons (\S\ref{sec:results-external}).}
\label{tab:boot}
\begin{tabular}{@{}lcccccc@{}}
\toprule
 Physio-HNet / AnyPPG & HR & SpO$_2$ & RR & NBP-S & NBP-D & NBP-M \\
\midrule
\multicolumn{7}{@{}l}{\emph{Static probe}, emergency department (MC-MED)} \\
\quad SSL / released & +.009 [$-$.013,\,+.029] & \cellcolor{gray!12}$-$.053 [$-$.102,\,$-$.008] & $-$.046 [$-$.099,\,+.004] & $-$.013 [$-$.051,\,+.023] & $-$.011 [$-$.046,\,+.022] & \textbf{$-$.048 [$-$.084,\,$-$.014]} \\
\quad + vitals / released & +.007 [$-$.015,\,+.028] & \cellcolor{gray!12}$-$.037 [$-$.084,\,+.007] & \textbf{+.092 [+.046,\,+.134]} & +.015 [$-$.022,\,+.050] & +.011 [$-$.024,\,+.044] & $-$.008 [$-$.044,\,+.026] \\
\quad + vitals / + vitals & +.014 [$-$.008,\,+.034] & \cellcolor{gray!12}$-$.035 [$-$.081,\,+.008] & \textbf{+.078 [+.034,\,+.119]} & +.010 [$-$.027,\,+.045] & $-$.014 [$-$.048,\,+.018] & $-$.010 [$-$.045,\,+.023] \\
\addlinespace[2pt]
\multicolumn{7}{@{}l}{\emph{Static probe}, operating room (MOVER)} \\
\quad SSL / released & \textbf{+.043 [+.016,\,+.068]} & \cellcolor{gray!12}+.014 [$-$.027,\,+.053] & \cellcolor{gray!12}$-$.016 [$-$.053,\,+.019] & $-$.008 [$-$.051,\,+.032] & +.032 [$-$.007,\,+.068] & +.006 [$-$.034,\,+.043] \\
\quad + vitals / released & \textbf{+.052 [+.026,\,+.076]} & \cellcolor{gray!12}+.014 [$-$.026,\,+.051] & \cellcolor{gray!12}+.025 [$-$.010,\,+.058] & \textbf{+.052 [+.012,\,+.089]} & \textbf{+.057 [+.019,\,+.092]} & \textbf{+.049 [+.010,\,+.085]} \\
\quad + vitals / + vitals & \textbf{+.035 [+.010,\,+.058]} & \cellcolor{gray!12}+.027 [$-$.013,\,+.064] & \cellcolor{gray!12}+.023 [$-$.012,\,+.056] & +.031 [$-$.007,\,+.066] & \textbf{+.046 [+.009,\,+.080]} & +.032 [$-$.005,\,+.066] \\
\addlinespace[2pt]
\multicolumn{7}{@{}l}{\emph{Recurrent probe}, emergency department (MC-MED)} \\
\quad SSL / released & $-$.004 [$-$.024,\,+.015] & \cellcolor{gray!12}+.005 [$-$.025,\,+.034] & $-$.015 [$-$.054,\,+.022] & +.017 [$-$.019,\,+.051] & $-$.018 [$-$.053,\,+.015] & $-$.009 [$-$.044,\,+.024] \\
\quad + vitals / released & $-$.000 [$-$.020,\,+.020] & \cellcolor{gray!12}+.012 [$-$.018,\,+.040] & \textbf{+.083 [+.043,\,+.120]} & \textbf{+.051 [+.015,\,+.086]} & +.022 [$-$.012,\,+.054] & +.030 [$-$.008,\,+.064] \\
\quad + vitals / + vitals & +.004 [$-$.016,\,+.023] & \cellcolor{gray!12}+.013 [$-$.016,\,+.041] & \textbf{+.090 [+.051,\,+.126]} & \textbf{+.041 [+.006,\,+.074]} & +.010 [$-$.023,\,+.041] & +.019 [$-$.017,\,+.052] \\
\addlinespace[2pt]
\multicolumn{7}{@{}l}{\emph{Recurrent probe}, operating room (MOVER)} \\
\quad SSL / released & $-$.009 [$-$.032,\,+.013] & \cellcolor{gray!12}+.017 [$-$.021,\,+.053] & \cellcolor{gray!12}$-$.015 [$-$.047,\,+.015] & +.011 [$-$.028,\,+.047] & +.020 [$-$.018,\,+.055] & +.008 [$-$.030,\,+.043] \\
\quad + vitals / released & $-$.009 [$-$.032,\,+.013] & \cellcolor{gray!12}+.013 [$-$.024,\,+.048] & \cellcolor{gray!12}+.028 [$-$.003,\,+.057] & +.031 [$-$.007,\,+.066] & \textbf{+.038 [+.001,\,+.072]} & +.027 [$-$.010,\,+.061] \\
\quad + vitals / + vitals & $-$.010 [$-$.032,\,+.011] & \cellcolor{gray!12}+.014 [$-$.023,\,+.049] & \cellcolor{gray!12}+.038 [+.007,\,+.067] & +.004 [$-$.032,\,+.038] & +.017 [$-$.019,\,+.050] & +.002 [$-$.033,\,+.035] \\
\bottomrule
\end{tabular}
\end{table}

\textbf{The two probes.} Every encoder outputs embeddings at its own rate, together with their times, and both probes use the same sequence of 60\,s bins, the charting interval. For encoders whose windows are shorter than 60\,s, a bin holds the mean of the embeddings within it. SIGMA-PPG reads the 240\,s ending at the end of each bin, so its windows overlap, and Physio-HNet contributes the beat embedding at the end of each bin. The
recurrent probe is a single-layer LSTM of width 128 with dropout $0.2$ and a
linear map to the targets, each label predicted from the hidden state at its own bin,
so nothing after a label enters its prediction. The static probe is the same
head without the recurrence, a two-layer network over the 240\,s of bins ending at the measurement being predicted. The encoder is frozen and only the probe trains, under the same $L_1$ loss and a fixed epoch budget, with no probe validation, so the reported number is one test of the final weights, at five probe seeds. Our own rows use the beat embeddings $\bemb_i$ of the frozen encoder, so the readout level that
\S\ref{sec:method-readout} adds during continued pretraining is not part of what
is probed here, and the 1.22\,M of App.~\ref{app:arch} is the whole of what
encodes for these tables.

\textbf{Seed variability and close results.} Both probes are run at five seeds and the
table reports the mean and standard deviation over them. Released weights carry
no pretraining seeds, so the spread reflects probe-training variability and not
pretraining variability. Patient-level intervals for the comparison with AnyPPG are in Table~\ref{tab:boot}. They cover patient sampling. Each pretrained encoder is a single run, so they do not cover the variability of pretraining. AnyPPG's emergency-department rows are also
in-domain, that cohort supplying about $72\%$ of its pretraining corpus, so an
encounter there may also not be novel to that model.

\textbf{Whether a patient crosses a split.} The splits are formed at the
encounter level, which leaves open whether one person appears on both sides of
one. Patient identifiers were used to check whether any patient appears in more than
one split. In the emergency department 10{,}001 encounters resolve to 9{,}039
patients, 7{,}239 of them in training, 908 in validation and 892 in test; in
the operating room 8{,}553 cases resolve to 8{,}463 patients, 5{,}925, 1{,}269
and 1{,}269 across the three. No patient lies in two of them in either cohort.

\textbf{Static versus recurrent probe.} Both probes use one precomputed sequence of bins per model, produced once by that encoder at its native window, so between the two
tables the head and its pooling change and nothing else does, for every model
and not only for ours. The direction of the difference is not the same in the two settings. In the emergency department the recurrent probe improves heart-rate estimation for every encoder and our systolic-pressure estimation, while in the operating room it worsens all three pressures for AnyPPG, SIGMA-PPG and ours. We
have no controlled explanation for that reversal.

\textbf{The two greyed columns.} Oxygen saturation is not determined by this input, because oximetry reads it from absorbance at two wavelengths and these recordings
carry one, so an encoder can recover only what correlates with the quantity. The
best cell reaches $0.07$. Operating-room respiratory rate is a property of
that cohort rather than of the encoders. Under general anaesthesia it is a
ventilator setting rather than an observed signal, and the repository's own data
dictionary lists it among ventilator parameters rather than among the monitored
vital signs \citep{mover2023}; it enters our data only through the
flowsheets of that repository's Epic subset. It is therefore scored on 249
cases where heart rate and oxygen saturation are scored on 1232 and 1233,
against 619 of 738 in the emergency department. What is left to explain is correspondingly narrow. Predicting the training mean costs $3.02$ breaths per
minute in the operating room against $3.58$ in the emergency department, and the
best model improves on it by $0.10$ rather than $0.45$, so the denominator is
small while the absolute error is the lower of the two cohorts.

\textbf{What is matched and what is not.} Architectures that emit embeddings
at different rates cannot be compared at a common window without changing one of
them, so each released encoder is run at the window it was trained for and its
output is brought to the shared 60\,s probe grid as in the two probes above, never by re-cutting
its input; a bin with no embedding carries the last filled one forward.
Table~\ref{tab:cards} states what that leaves unmatched, namely parameter count, native input window and input sampling rate.

\section{Long context}\label{app:longcontext}

This appendix collects the experiments on long context in \S\ref{sec:results-context}. App.~\ref{app:context} varies the context available at evaluation, App.~\ref{app:hypotension} tests a forecasting task that depends on hours of recording, and App.~\ref{app:runtime} reports the cost of processing such inputs.

\subsection{Varying context length at evaluation}\label{app:context}

The encoder is A2 at 400k pretraining steps, continued on the
ICU cohort with the encoder trainable throughout and the self-supervised
terms retained as a regularizer, evaluated at its best validation epoch. Continued
pretraining uses two-hour windows on the training split of this cohort, and the
context-length experiment runs inference on its held-out split with the same weights at every context length. 

\begin{table}[tb]
\centering\footnotesize\setlength{\tabcolsep}{1.8pt}
\caption{Numerical values for the context-length experiment of Figure~\ref{fig:context}(a,\,b) on held-out
MIMIC-III recordings. Results are reported as $R^2$ and MAE, with MAE units as in Table~\ref{tab:probe}. Every context
length uses the same checkpoint, supervision heads and vital-sign measurements, with the recurrent state set to zero at the start of each input.}
\label{tab:context}
\begin{tabular}{lcccccccccccc}
\toprule
 Context & \multicolumn{2}{c}{HR} & \multicolumn{2}{c}{RR} & \multicolumn{2}{c}{SpO$_2$} & \multicolumn{2}{c}{ABP-S} & \multicolumn{2}{c}{ABP-D} & \multicolumn{2}{c}{ABP-M} \\
\cmidrule(lr){2-3} \cmidrule(lr){4-5} \cmidrule(lr){6-7} \cmidrule(lr){8-9} \cmidrule(lr){10-11} \cmidrule(lr){12-13}
& $R^2$ & MAE & $R^2$ & MAE & $R^2$ & MAE & $R^2$ & MAE & $R^2$ & MAE & $R^2$ & MAE \\
\midrule
30\,s & .710 & 5.96 & .104 & 3.85 & $-$.002 & 2.46 & $-$.324 & 21.92 & $-$.106 & 11.75 & $-$.364 & 15.56 \\
2\,min & .822 & 4.25 & .258 & 3.36 & .099 & 2.26 & $-$.115 & 19.88 & $-$.079 & 11.61 & $-$.245 & 14.76 \\
5\,min & .821 & 4.51 & .330 & 3.17 & .107 & 2.21 & $-$.042 & 19.14 & $-$.092 & 11.72 & $-$.210 & 14.52 \\
15\,min & .845 & 4.03 & .402 & 2.95 & .117 & 2.19 & .108 & 17.56 & .031 & 10.85 & $-$.024 & 13.12 \\
30\,min & .852 & 3.83 & .434 & 2.85 & .117 & 2.19 & .155 & 16.98 & .083 & 10.41 & .052 & 12.49 \\
1\,h & .860 & 3.66 & .453 & 2.78 & .120 & 2.20 & .175 & 16.71 & .115 & 10.13 & .096 & 12.12 \\
2\,h & .867 & 3.53 & .465 & 2.74 & .121 & 2.19 & .189 & 16.55 & .138 & 9.93 & .127 & 11.85 \\
\bottomrule
\end{tabular}
\end{table}

\protect\textbf{Measurements and inputs.} The experiment scores vital-sign measurements in the held-out split that have at least two hours of continuous recording before them. For a context length $C$ and a measurement at time $T$, the input is the $C$ seconds preceding the 30\,s segment that contains $T$, together with that segment, fed as one input whose recurrent state is set to zero at its first sample. The state therefore integrates exactly the
recording in that input, so a row labelled $C$ carries $C$ seconds of
context; because the recording is stored in 30\,s segments, the realised context length falls in
$[C, C+30\,\text{s}]$ and the label is its lower bound. The same measurements are scored at every context length.

\textbf{Cutting the window at the label.} No signal after $T$ is admitted. Rather than truncating the sample array, which would misalign its 30\,s segments, the valid length is set to the sample index of $T$. The encoder turns it into a token mask and each router
intersects its boundaries with that mask. The last valid position is itself an
endpoint (\S\ref{sec:method-encoder}), so the chunk in progress at $T$ closes
there rather than being dropped. Under the chunk-end convention it covers the span
since the previous boundary, and what the model holds at $T$ therefore includes
that final unit, shorter than a cardiac cycle. This is the readout
of \S\ref{sec:method-readout}. Measurement times after $T$ are dropped as well.

\textbf{Verification.} Four assertions run before the experiment and are recorded
with it. The configuration is compared field by field against the one stored in
the checkpoint. The code that builds the evaluation windows must reproduce the dataset's own windows where
the two overlap. Overwriting the samples after $T$ with a different recording's,
at unchanged length, must leave the prediction at $T$ bit-identical, and it does on every input tested; this verifies that the estimates use only signal at or
before $T$. And feeding one input as two windows with state carried across the boundary between the two windows must differ from feeding it with the state reset there,
which confirms that the recurrent state rather than the windowing is what carries
the context.

\protect\textbf{Evaluation set.} Of the measurements with two hours of preceding recording, 3475 readings, about a fifth, fall inside a recording
gap and have no waveform at their own instant; they are dropped. The final
evaluation set contains 12\,880 measurements over 651 encounters for heart rate, 12\,655 and 12\,312 over the
same encounters for respiratory rate and oxygen saturation, and near 3530 over 227
encounters for each arterial pressure, the pressures being scarcer because they
require an arterial line.

\textbf{Effect of context length.} From the shortest context to the longest,
$R^2$ rises by 0.157 for heart rate, 0.361 for respiratory rate and 0.123 for
oxygen saturation, and by 0.513, 0.244 and 0.491 for systolic, diastolic and mean
pressure. Mean absolute error falls by 41\% for heart rate, 29\% for respiratory
rate, 11\% for oxygen saturation and 15 to 24\% across the pressures. Oxygen
saturation is the one target that stops early. It gains almost all of that by
fifteen minutes and is flat from there, its error moving by $0.01$ over the longer context lengths.

\subsection{Forecasting intraoperative hypotension}\label{app:hypotension}

\protect\textbf{Task.} At a prediction time $T$, the probe predicts whether cuff mean arterial pressure falls below 65\,mmHg within $(T, T+h]$, for horizons $h$ of 5, 10 and 15 minutes. It uses only the waveform before $T$, with at least one hour of continuous recording, and receives no blood pressure. Prediction times are spaced five minutes apart, and times at which the patient is already hypotensive are left out.

\protect\textbf{Encoders and probe.} Physio-HNet carries its recurrent state through the recording before $T$. The released encoders, Chronos, MOMENT and the pyPPG features are computed on their own short windows, as in App.~\ref{app:baselines}. The frozen features form 60\,s bins as in App.~\ref{app:baselines}, and an LSTM of width 128 reads the bins of the whole recording before $T$, with one output per horizon, trained with binary cross-entropy. A validation set of 15\% of the training patients, shared by all encoders and seeds, selects the epoch by the mean AUROC over the three horizons, with patience 5 and at most 20 epochs. The test set is evaluated once.

\protect\textbf{Cohort.} The task uses MOVER. The test set has 867 patients, with 17{,}405, 19{,}015 and 20{,}288 prediction times at 5, 10 and 15 minutes and positive rates of 8.1\%, 12.5\% and 15.4\%. Every encoder is scored on the same prediction times (Table~\ref{tab:hypotension}).

\protect\textbf{Context carried by the encoder.} The LSTM reads the whole recording before $T$, so every encoder receives that hour through the probe. Two controls separate the context carried by the encoder from the context read by the probe (Tables~\ref{tab:hypo-controls} and~\ref{tab:hypo-paired}). In the first, the recurrent state of Physio-HNet is set to zero at the start of each 60\,s bin, so the beat embedding at the end of a bin covers that bin alone. In the second, an MLP predicts from the last bin alone, so the probe no longer aggregates across bins. It maps the embedding of each encoder to 128 dimensions and then to the three horizons. Each setting trains its own probe with the same protocol. Paired patient-level intervals are computed as in Table~\ref{tab:boot}, with AUROC and AUPRC in place of $R^2$.

\protect\textbf{Results of the controls.} With the last bin alone, the SSL encoder has higher AUROC than AnyPPG at all three horizons, by .021 to .023, and AUPRC level with it. Most of this gap remains when the state is reset every 60\,s, so the difference does not depend on state carried beyond 60\,s. With the LSTM, the two are level whether the state is carried or reset. After continued pretraining, carrying the state raises AUROC at 10 and 15 minutes and AUPRC at 5 and 10 minutes under the LSTM, and AUROC at 10 minutes with the last bin alone. For the SSL encoder, pretrained on five-minute windows, no difference between carried and reset state is significant.

\setcounter{table}{15}%
\begin{table}[t]
\centering\scriptsize\setlength{\tabcolsep}{4pt}
\caption{State-reset controls for hypotension forecasting on MOVER. \emph{Carried} means that the recurrent state of Physio-HNet runs through the recording, and \emph{reset} means that it is set to zero at the start of each 60\,s bin. The upper rows use the LSTM over the bins before the prediction time, and the lower rows predict from the last 60\,s bin alone. Rows with the state carried repeat Table~\ref{tab:hypotension}. Values are the mean and standard deviation over five probe seeds.}
\label{tab:hypo-controls}
\begin{tabular}{@{}lcccccc@{}}
\toprule
& \multicolumn{2}{c}{5\,min} & \multicolumn{2}{c}{10\,min} & \multicolumn{2}{c}{15\,min} \\
\cmidrule(lr){2-3} \cmidrule(lr){4-5} \cmidrule(lr){6-7}
& AUROC & AUPRC & AUROC & AUPRC & AUROC & AUPRC \\
\midrule
\multicolumn{7}{@{}l}{\emph{LSTM over the bins before the prediction time}} \\
Physio-HNet {\scriptsize(SSL, carried)} & .704$\pm$.004 & .165$\pm$.003 & .674$\pm$.005 & .222$\pm$.003 & .660$\pm$.006 & .255$\pm$.004 \\
Physio-HNet {\scriptsize(SSL, reset)} & .703$\pm$.002 & .170$\pm$.004 & .675$\pm$.002 & .227$\pm$.003 & .663$\pm$.002 & .261$\pm$.003 \\
Physio-HNet {\scriptsize(+ vitals, carried)} & .705$\pm$.001 & .181$\pm$.004 & .681$\pm$.001 & .235$\pm$.003 & .676$\pm$.002 & .266$\pm$.002 \\
Physio-HNet {\scriptsize(+ vitals, reset)} & .704$\pm$.005 & .167$\pm$.006 & .674$\pm$.004 & .221$\pm$.007 & .661$\pm$.004 & .256$\pm$.007 \\
\addlinespace[2pt]
\multicolumn{7}{@{}l}{\emph{Last 60\,s bin alone}} \\
Physio-HNet {\scriptsize(SSL, carried)} & .683$\pm$.001 & .143$\pm$.001 & .655$\pm$.001 & .198$\pm$.002 & .636$\pm$.001 & .228$\pm$.001 \\
Physio-HNet {\scriptsize(SSL, reset)} & .681$\pm$.003 & .141$\pm$.002 & .653$\pm$.002 & .197$\pm$.002 & .634$\pm$.002 & .225$\pm$.002 \\
Physio-HNet {\scriptsize(+ vitals, carried)} & .690$\pm$.001 & .150$\pm$.001 & .660$\pm$.001 & .196$\pm$.001 & .641$\pm$.001 & .220$\pm$.001 \\
Physio-HNet {\scriptsize(+ vitals, reset)} & .686$\pm$.001 & .144$\pm$.001 & .655$\pm$.002 & .191$\pm$.002 & .639$\pm$.001 & .218$\pm$.001 \\
\bottomrule
\end{tabular}
\end{table}

\begin{table}[t]
\centering\tiny\setlength{\tabcolsep}{1.5pt}
\caption{Paired differences with their patient-level 95\% intervals for the controls of Table~\ref{tab:hypo-controls}, computed as in Table~\ref{tab:boot}. The upper rows give Physio-HNet (SSL) minus AnyPPG, and the lower rows give Physio-HNet with the state carried minus the same encoder with the state reset. Bold marks intervals that exclude zero.}
\label{tab:hypo-paired}
\begin{tabular}{@{}lcccccc@{}}
\toprule
& \multicolumn{3}{c}{AUROC} & \multicolumn{3}{c}{AUPRC} \\
\cmidrule(lr){2-4} \cmidrule(lr){5-7}
& 5\,min & 10\,min & 15\,min & 5\,min & 10\,min & 15\,min \\
\midrule
\multicolumn{7}{@{}l}{\emph{Physio-HNet (SSL) minus AnyPPG}} \\
\quad Last bin, carried & \textbf{+.023 [+.011,\,+.035]} & \textbf{+.021 [+.009,\,+.033]} & \textbf{+.021 [+.008,\,+.034]} & $-$.005 [$-$.017,\,+.007] & +.001 [$-$.013,\,+.015] & +.008 [$-$.007,\,+.023] \\
\quad Last bin, reset & \textbf{+.021 [+.009,\,+.033]} & \textbf{+.019 [+.007,\,+.031]} & \textbf{+.019 [+.006,\,+.032]} & $-$.007 [$-$.019,\,+.005] & .000 [$-$.014,\,+.014] & +.005 [$-$.010,\,+.020] \\
\quad LSTM, carried & +.010 [$-$.002,\,+.022] & +.005 [$-$.006,\,+.016] & +.004 [$-$.008,\,+.016] & $-$.005 [$-$.019,\,+.009] & $-$.004 [$-$.018,\,+.010] & $-$.004 [$-$.019,\,+.011] \\
\quad LSTM, reset & +.008 [$-$.005,\,+.022] & +.006 [$-$.005,\,+.019] & +.008 [$-$.005,\,+.020] & +.000 [$-$.010,\,+.010] & +.001 [$-$.010,\,+.011] & +.002 [$-$.008,\,+.013] \\
\addlinespace[2pt]
\multicolumn{7}{@{}l}{\emph{Carried minus reset}} \\
\quad + vitals, LSTM & +.001 [$-$.005,\,+.007] & \textbf{+.007 [+.001,\,+.013]} & \textbf{+.015 [+.008,\,+.022]} & \textbf{+.014 [+.005,\,+.023]} & \textbf{+.014 [+.004,\,+.024]} & +.010 [$-$.001,\,+.021] \\
\quad + vitals, last bin & +.004 [.000,\,+.008] & \textbf{+.005 [+.001,\,+.009]} & +.002 [$-$.003,\,+.007] & +.006 [$-$.001,\,+.013] & +.005 [$-$.003,\,+.013] & +.002 [$-$.006,\,+.010] \\
\quad SSL, LSTM & +.001 [$-$.005,\,+.007] & $-$.001 [$-$.007,\,+.005] & $-$.003 [$-$.010,\,+.004] & $-$.005 [$-$.014,\,+.004] & $-$.005 [$-$.015,\,+.005] & $-$.006 [$-$.017,\,+.005] \\
\quad SSL, last bin & +.002 [$-$.002,\,+.006] & +.002 [$-$.002,\,+.006] & +.002 [$-$.003,\,+.007] & +.002 [$-$.004,\,+.008] & +.001 [$-$.005,\,+.007] & +.003 [$-$.004,\,+.010] \\
\bottomrule
\end{tabular}
\end{table}
\setcounter{table}{9}

\subsection{Runtime and memory}\label{app:runtime}

Table~\ref{tab:runtime} compares A2 and the fixed-stride variant C. Timing uses one RTX 4070 Ti GPU with 12\,GB in fp32 and is the median of seven runs. Working memory is the peak minus the memory in use before the run. C has no router and is not faster than A2 in any setting. On two hours in one call, A2 takes 32\,ms and 890\,MB.

\begin{table}[h]
\centering\scriptsize\setlength{\tabcolsep}{4pt}
\caption{Wall-clock time and working memory. A streamed input is fed in pieces of the stated length with the recurrent state carried, and the other inputs in one call.}
\label{tab:runtime}
\begin{tabular}{lccc}
\toprule
 Input & Batch & A2 & C \\
\midrule
1\,min, 1\,s pieces & 1 & 571\,ms, 1.1\,MB & 632\,ms, 1.4\,MB \\
\quad median per piece &  & 9.1\,ms & 9.6\,ms \\
\quad real-time factor &  & .0095 & .0105 \\
1\,min, one call & 1 & 10.8\,ms, 8.1\,MB & 12.0\,ms, 8.1\,MB \\
2\,h, 5\,min pieces & 1 & 242\,ms, 38\,MB & 247\,ms, 38\,MB \\
2\,h, 5\,min pieces & 8 & 337\,ms, 300\,MB & 438\,ms, 298\,MB \\
2\,h, one call & 1 & 32\,ms, 890\,MB & 39\,ms, 889\,MB \\
2\,h, one call & 8 & 241\,ms, 7{,}079\,MB & 266\,ms, 7{,}080\,MB \\
\bottomrule
\end{tabular}
\end{table}

\section{The four chunking variants}\label{app:arms}

This appendix follows the four chunking variants that \S\ref{sec:results-boundary} compares. App.~\ref{app:variants} defines them, using the landmark targets of App.~\ref{app:fiducials}. App.~\ref{app:variants-transfer} reports their transfer to the external cohorts together with the controls of continued pretraining and a flat model, and App.~\ref{app:geometry} gives their reconstruction and geometry under each objective of \S\ref{sec:results-inversion}. App.~\ref{app:anchoring-effect} compares each variant before and after continued pretraining, and App.~\ref{app:qualitative} shows these comparisons window by window.

\subsection{Definitions of the variants}
\label{app:variants}

The four variants share the pretraining data, encoder architecture, chunk-end convention, and optimization budget.
They differ in boundary mechanisms and supervision, which
Table~\ref{tab:arms-spec} summarizes.
Objective ablations are conducted within each variant. The objective configurations used in continued pretraining
use waveform reconstruction without next-beat prediction for A1,
A2, and B, and both objectives for C. Consequently,
comparisons among A1, A2, B and C after continued pretraining do not
isolate boundary placement alone.

\paragraph{Convolutional router (A1).}
A1 uses a convolutional router with kernel width 15,
corresponding to a receptive field of $\pm7$ tokens,
\begin{equation}
p_t = \sigma\Big(\mathrm{Conv}^{1}\big(\mathrm{GELU}(\mathrm{Conv}^{15}
      ([\ctok;\,\Delta\ctok;\,\Delta^2\ctok]))\big)\Big)_t ,
\qquad b_t = \mathbb{1}_{\{p_t>1/2\}},
\end{equation}
where $\sigma$ is the logistic function. Both K0 and K1
receive per-position binary cross-entropy supervision from
detected physiological boundaries. Neither level uses rate
regularization. The centered convolution makes A1's boundary
placement non-causal; A1 serves only as an experimental control.

\paragraph{Physiologically supervised pairwise router (A2).}
A2 is the configuration proposed in
\S\ref{sec:method-chunking}. At K0, ranking, threshold,
and rate losses have weights 1.0, 0.5, and 1.0.
Ranking uses margin 0.15 and negatives within
$\pm10$ tokens. At K1, the one-per-cycle, consistency,
threshold, and rate losses have weights 1.0, 1.0,
0.5, and 1.0, respectively. Full definitions appear
in App.~\ref{app:components}.

\paragraph{Pairwise router without boundary-location supervision (B).}
B uses the same pairwise cosine router as A2 but receives
no boundary-location supervision. A symmetric hinge loss on $|p_t-1/2|$, with margin 0.15 and weight 16.0, encourages confident decisions without specifying where boundaries should occur. Rate regularization is
retained at both levels. A2 and B both cap K0 boundary
counts at 3000 per sequence.

\paragraph{Fixed-stride chunking (C).}
C replaces learned boundaries with deterministic strides
derived from each window's reference landmark and beat
rates,
\begin{equation}
b_t = \mathbb{1}_{\{t \equiv 0 \;(\mathrm{mod}\; S)\}},
\qquad S = \mathrm{round}(1/\tau),
\end{equation}
where $\tau$ is the window's landmark rate and the same
construction is applied at the beat level with $S'$ from
its beat rate. Positions are selected at regular intervals,
without using landmark locations. Neither level uses
boundary losses. A router is instantiated for architectural
consistency but is not consulted by chunk selection and
receives no gradient.

\begin{table}[t]
\centering
\small
\setlength{\tabcolsep}{4pt}
\caption{Router mechanisms and boundary-training objectives of the four variants at the
sub-beat (K0) and beat (K1) levels. BCE is binary cross-entropy; the individual loss terms
are defined in App.~\ref{app:components} and App.~\ref{app:variants}.}
\label{tab:arms-spec}
\begin{tabular}{llll}
\toprule
 Variant & Router & K0 objectives & K1 objectives \\
\midrule
A1 & Convolutional
   & BCE
   & BCE \\
A2 & Pairwise cosine
   & Rank, threshold, rate
   & One-per-cycle, consistency, threshold, rate \\
B  & Pairwise cosine
   & Symmetric margin, rate
   & Symmetric margin, rate \\
C  & Fixed stride
   & None
   & None \\
\bottomrule
\end{tabular}
\end{table}

\subsection{Transfer of the four variants on the external cohorts}
\label{app:variants-transfer}

Table~\ref{tab:probe} compares A2 with the released encoders. Table~\ref{tab:probe-arms} places all four variants on that same
benchmark, each frozen, before and after continued pretraining, so that the boundary comparison of
\S\ref{sec:results-boundary}, which is made on MIMIC-III, can also be made on the two cohorts that supplied no pretraining data. The A2 rows repeat
the Physio-HNet rows of Table~\ref{tab:probe}; the other variants are encoded
and probed on the same measurements, with the same seeds and probe-training budget
(App.~\ref{app:baselines}). The caveats of App.~\ref{app:variants} carry over. The variants differ by more than boundary placement, so the A2--B contrast is the
one that isolates boundary-location supervision.

Table~\ref{tab:probe-arms} also includes three controls of continued pretraining for A2. Trained from scratch with the clinical objective alone, the architecture reaches blood-pressure $R^2$ between $-.035$ and $.012$ and heart-rate $R^2$ between $.36$ and $.65$. Its routers then receive no boundary supervision, and the beat level places no boundaries. With the boundary supervision kept, heart-rate $R^2$ rises to between $.67$ and $.91$, close to A2 \emph{+ vitals}, while blood-pressure $R^2$ stays below A2 \emph{SSL} in every setting. The labels alone therefore do not produce the transfer. Without the self-supervised terms, continued pretraining gives blood-pressure $R^2$ level with the retained configuration in the emergency department and slightly below it in the operating room, and lower respiratory-rate $R^2$ in the emergency department, $.149$ against $.204$ under the static probe and $.174$ against $.217$ under the recurrent probe.

Table~\ref{tab:probe-arms} also includes a flat model of the same size, which keeps the stacks of A2 without the routers and so runs every stack on each token (App.~\ref{app:readout}). After continued pretraining, A2 has higher blood-pressure $R^2$ than the flat model for every target in every cohort--probe setting, by $.032$ to $.142$. Before it, A2 is higher by $.013$ to $.163$, except on diastolic pressure under the recurrent probe in the emergency department, where the two are level. At the same size and state carry, the hierarchy therefore improves the representation.

Table~\ref{tab:arms-cp} evaluates A2, A2 ($w_{\mathrm{ssl}}{=}0$) and A2 (scratch) on the four benchmarks of Table~\ref{tab:arms}. After continued pretraining, the four-task mean of A2 is $.804$, against $.812$ before it. Without the self-supervised terms it is $.763$, lower mainly in atrial fibrillation, and trained from scratch it is $.645$. Retaining the self-supervised terms therefore keeps the representation general beyond vital signs.

Table~\ref{tab:probe-arms} also includes two variants that supervise boundary locations at one level only, landmarks at K0 (K0-only) or cardiac cycles at K1 (K1-only), and are otherwise trained as A2. With A2 and B they complete a 2$\times$2 design, and they are shown after self-supervised pretraining. Each has lower blood-pressure $R^2$ than A2 in every cohort--probe setting, and lower than B except under the static probe in the operating room, so the supervision of the two levels works together.

Continued pretraining improves pressure prediction under every boundary
mechanism. Over the four variants, the four cohort--probe combinations (two cohorts, each with a static and a recurrent probe) and the three pressures, MAE falls in all 48 settings and $R^2$ rises in 47, the exception
being B on the emergency-department static probe, where it is level at
$.242$. Improvements after continued pretraining are therefore
observed under all four variants.

After continued pretraining, A2 holds a consistent pressure advantage over B and C. Against B it takes the higher $R^2$
in eleven of the twelve pressure settings and is level in the twelfth, and the
lower MAE in all twelve; against C it takes both in all twelve.

A1 achieves higher $R^2$ and lower MAE than A2 in five of the twelve settings,
and the five are not scattered. They are all three pressures under the operating-room
static probe, and the diastolic pressure under both emergency-department probes.
A1 is competitive on this benchmark, and what A2 offers
against it is a causal boundary rule, not uniformly better transfer.

\begin{table}[tb]
\centering\tiny\setlength{\tabcolsep}{1.0pt}
\caption{Frozen-encoder transfer of the four variants on MC-MED and MOVER, before (\emph{SSL}) and after (\emph{+ vitals}) continued pretraining. Each variant uses the objective configuration selected in \S\ref{sec:results-inversion}. Probes, measurements, protocol and MAE units are those of Table~\ref{tab:probe} (App.~\ref{app:baselines}); values are the mean and standard deviation over five probe-training seeds. Blue marks the best value within a cohort-probe block, shading identifies A2, and grey marks the columns excluded from encoder comparisons (\S\ref{sec:results-external}). The A2 rows also appear in Table~\ref{tab:probe}. K0-only and K1-only supervise boundary locations at one level only and are shown after self-supervised pretraining (App.~\ref{app:variants-transfer}). A2 ($w_{\mathrm{ssl}}{=}0$) repeats continued pretraining without the self-supervised terms, and A2 (scratch) trains the same architecture from scratch with the clinical objective alone. A2 (scratch$^\dagger$) also keeps the boundary supervision, and Flat has the stacks of A2 without the routers (App.~\ref{app:readout}).}
\label{tab:probe-arms}
\begin{tabular}{lcccccccccccc}
\toprule
& \multicolumn{2}{c}{HR} & \multicolumn{2}{c}{SpO$_2$} & \multicolumn{2}{c}{RR} & \multicolumn{2}{c}{NBP-S} & \multicolumn{2}{c}{NBP-D} & \multicolumn{2}{c}{NBP-M} \\
\cmidrule(lr){2-3} \cmidrule(lr){4-5} \cmidrule(lr){6-7} \cmidrule(lr){8-9} \cmidrule(lr){10-11} \cmidrule(lr){12-13}
& $R^2$ & MAE & $R^2$ & MAE & $R^2$ & MAE & $R^2$ & MAE & $R^2$ & MAE & $R^2$ & MAE \\
\midrule
\multicolumn{13}{l}{\emph{Static probe}, emergency department (MC-MED)} \\
\quad A1 {\scriptsize(SSL)} & .900{\fontsize{4.3}{4.3}\selectfont$\pm$.007} & 2.91{\fontsize{4.3}{4.3}\selectfont$\pm$0.19} & \cellcolor{gray!12}.001{\fontsize{4.3}{4.3}\selectfont$\pm$.034} & \cellcolor{gray!12}1.53{\fontsize{4.3}{4.3}\selectfont$\pm$0.07} & .043{\fontsize{4.3}{4.3}\selectfont$\pm$.092} & 3.45{\fontsize{4.3}{4.3}\selectfont$\pm$0.14} & .230{\fontsize{4.3}{4.3}\selectfont$\pm$.031} & 15.54{\fontsize{4.3}{4.3}\selectfont$\pm$0.22} & .173{\fontsize{4.3}{4.3}\selectfont$\pm$.019} & 10.74{\fontsize{4.3}{4.3}\selectfont$\pm$0.09} & .178{\fontsize{4.3}{4.3}\selectfont$\pm$.032} & 10.97{\fontsize{4.3}{4.3}\selectfont$\pm$0.12} \\
\quad A1 {\scriptsize(+ vitals)} & .897{\fontsize{4.3}{4.3}\selectfont$\pm$.008} & 2.94{\fontsize{4.3}{4.3}\selectfont$\pm$0.23} & \cellcolor{gray!12}.010{\fontsize{4.3}{4.3}\selectfont$\pm$.087} & \cellcolor{gray!12}1.51{\fontsize{4.3}{4.3}\selectfont$\pm$0.06} & .172{\fontsize{4.3}{4.3}\selectfont$\pm$.086} & 3.17{\fontsize{4.3}{4.3}\selectfont$\pm$0.16} & .249{\fontsize{4.3}{4.3}\selectfont$\pm$.030} & 15.35{\fontsize{4.3}{4.3}\selectfont$\pm$0.25} & \best{.205{\fontsize{4.3}{4.3}\selectfont$\pm$.013}} & \best{10.47{\fontsize{4.3}{4.3}\selectfont$\pm$0.10}} & .201{\fontsize{4.3}{4.3}\selectfont$\pm$.047} & 10.82{\fontsize{4.3}{4.3}\selectfont$\pm$0.22} \\
\bottomrule
\end{tabular}
\end{table}

\begin{table}[h]
\centering\scriptsize\setlength{\tabcolsep}{6pt}
\caption{A2 on the four benchmarks of Table~\ref{tab:arms}, before (\emph{SSL}) and after (\emph{+ vitals}) continued pretraining, with two of the controls of Table~\ref{tab:probe-arms}. Scores are as in Table~\ref{tab:arms}, from one probe-training seed. The \emph{SSL} and AnyPPG rows are repeated from it.}
\label{tab:arms-cp}
\begin{tabular}{l cccc c}
\toprule
& WESAD & DeepBeat & PTT-PPG & Real-World & \\
& emotion & AF & activity & identity & mean \\
\midrule
 A2 \emph{SSL} & .77 & .72 & .77 & 1.00 & .812 \\
A2 \emph{+ vitals} & .79 & .70 & .73 & 1.00 & .804 \\
A2 ($w_{\mathrm{ssl}}{=}0$) & .73 & .60 & .76 & .95 & .763 \\
A2 (scratch) & .60 & .53 & .64 & .81 & .645 \\
\midrule
 AnyPPG & .76 & .69 & .77 & 1.00 & .804 \\
\bottomrule
\end{tabular}
\end{table}

\clearpage

\subsection{Reconstruction and geometry under each objective}\label{app:geometry}

This subsection complements the objective ablation of \S\ref{sec:results-inversion}.

Table~\ref{tab:geometry} reports reconstruction and embedding-geometry metrics
for the checkpoints evaluated downstream in Table~\ref{tab:arms}, so both sets of numbers come from the same checkpoints.

\begin{table}[h]
\centering\small\setlength{\tabcolsep}{6pt}
\caption{Waveform reconstruction and beat-embedding geometry for the objective ablations of
Table~\ref{tab:arms}. MSE and Pearson $r$ measure reconstruction; \emph{adj} is the
adjacent-embedding cosine similarity and \emph{dim} the effective dimensionality. A dash marks a row trained without the reconstruction objective, which therefore has no reconstruction error. Blue marks, within each variant, the best reconstruction, the lowest adjacent similarity and the highest effective
dimensionality.}
\label{tab:geometry}
\begin{tabular}{l cc cc}
\toprule
& \multicolumn{2}{c}{Reconstruction} & \multicolumn{2}{c}{Geometry} \\
\cmidrule(lr){2-3}\cmidrule(lr){4-5}
& MSE & $r$ & adj & dim \\
\midrule
\multicolumn{5}{l}{\emph{A1}, supervised placement, convolutional router} \\
\quad both & 0.0059 & .964 & .93 & 17.5 \\
\quad recall only & \best{0.0039} & \best{.967} & .30 & 51.7 \\
\quad next-beat only & -- & -- & .95 & 12.2 \\
\addlinespace[2pt]
\multicolumn{5}{l}{\emph{A2}, supervised placement, pairwise router} \\
\quad both & 0.0080 & .960 & .90 & 20.7 \\
\quad recall only & \best{0.0053} & \best{.964} & .31 & 66.8 \\
\quad next-beat only & -- & -- & .97 & 13.1 \\
\addlinespace[2pt]
\multicolumn{5}{l}{\emph{B}, unsupervised placement, same router as A2} \\
\quad both & 0.0160 & .953 & .16 & 30.3 \\
\quad recall only & \best{0.0039} & \best{.962} & .28 & 63.1 \\
\quad next-beat only & -- & -- & .98 & 3.5 \\
\addlinespace[2pt]
\multicolumn{5}{l}{\emph{C}, fixed stride, no router} \\
\quad both & 0.0008 & .974 & .80 & 28.5 \\
\quad recall only & \best{0.0002} & \best{.975} & .06 & 106.5 \\
\quad next-beat only & -- & -- & .98 & 3.9 \\
\bottomrule
\end{tabular}
\end{table}

The reconstruction columns do not order the variants the way the downstream columns
of Table~\ref{tab:arms} do. The best reconstruction, MSE $0.0002$ at $r$ $0.975$,
belongs to C under reconstruction alone, whose four-task mean is third-lowest of the twelve pretraining rows, while the best four-task mean comes
with a reconstruction error more than twenty times larger. Selecting an objective
by reconstruction and selecting it by downstream performance therefore give
different answers on these runs. This agrees with the analysis of \citet{balestriero2024reconstruction} for images.

The geometry columns separate the two objectives. Removing the next-beat term
raises effective dimensionality by a factor of two to four in every variant and lowers adjacent-embedding similarity wherever it was high. Including the
next-beat term is therefore associated with higher adjacent-embedding similarity
and lower effective dimensionality, a change of geometry that is not a uniform
gain or loss downstream.

\subsection{Effects of continued pretraining}\label{app:anchoring-effect}

Continued pretraining updates the whole encoder, including its routers, and every result after it uses the updated encoder. This subsection therefore compares each variant before and after continued pretraining, on boundary accuracy, waveform reconstruction and representation geometry.

\subsubsection*{Analysis sets and measures}\label{app:ace-setup}

The four variants of \S\ref{sec:setup} are evaluated twice on the same windows, once at the
end of self-supervised pretraining and once after continued pretraining, over 600
held-out windows of the emergency-department cohort that neither stage trained on.
Each variant carries the objective \S\ref{sec:results-inversion} selected for it.

We measure boundary accuracy relative to a rate-matched grid. It is the F1 of the boundaries against the detected landmarks, counting a boundary as a match if it lies within 100\,ms of a landmark, minus the F1 of a uniform grid emitting the same number of
boundaries in the same window, averaged over eight grid phases. The subtraction is
needed because sub-beat landmarks lie about 250\,ms apart, so a grid of the right rate
scores about $0.78$ with no localisation at all and a raw F1 cannot be interpreted on its own. Boundaries and landmarks both lie on 50\,ms tokens, so a match can also be required within 50\,ms (one token) or on the landmark's own token. Within 100\,ms the grid scores close to chance, which leaves little room above it, so Table~\ref{tab:anchoring} also gives A2's raw sub-beat F1 when a boundary must fall on the landmark's own token.

For each window, the beat embeddings are smoothed with a 15-beat moving average, and $r_t$ is the Pearson correlation between the distance of two smoothed embeddings and the time between them. $\Delta r_t$ is $r_t$ minus the same quantity after the beats of that window are shuffled, which removes the correlation the moving average creates on its own.

Both baselines vary from window to window, so each is computed within its window before results are aggregated across windows. One limit applies throughout. Each variant is evaluated at its own checkpoint of continued pretraining, selected on validation, and those fell between
139.4k and 191.7k steps of that stage against the 400k of the pretraining budget, a
1.4-fold spread among the variants that the comparison does not control for. Table~\ref{tab:anchoring} gives the medians.

\subsubsection*{Boundary accuracy and waveform reconstruction}\label{app:ace-boundary}

\textbf{The two levels respond differently, and the direction depends on whether the
boundaries were supervised.} At the beat level boundary accuracy rises for A2,
$+.583$ to $+.626$, and falls for B, $+.480$ to $+.219$. The two share a router and an
objective and differ only in whether anything told the router where a boundary belongs.
At the sub-beat level, A2's boundary accuracy within 100\,ms falls from $+.085$ to $+.019$, but the change is in the grid rather than in A2. A2's own F1 moves only from $.846$ to $.833$, while the rate-matched grid rises from $.751$ to $.776$, because A2's sub-beat boundary rate rises from $231$ to $277$ per minute and a denser grid lies within 100\,ms of more landmarks by chance. When a match is required within 50\,ms, the grid falls to $.519$/$.557$, and on the landmark's own token to $.180$/$.193$ (chance about $.17$), whereas A2 stays at $.839$/$.827$ and $.824$/$.814$ (before/after; medians over the same 600 windows). C sits at zero at both levels and does not move, so its fixed-stride boundaries do no better than a uniform grid at the same rate.

Reconstruction separates A2 from the rest. It is the only variant whose waveform error falls during continued pretraining, from $.0144$ to $.0049$, while the other three rise; C, which reconstructs best of all before continued pretraining at $.0007$, ends
worst at $.0106$.

\protect\textbf{Boundary accuracy and transfer.} A1 has the highest boundary accuracy at both levels, before and after, yet the lowest four-task mean among A1, A2 and B, $.784$ against $.812$ and $.797$ in Table~\ref{tab:arms}. A1's router is a separate convolutional network that can locate landmarks from the encoder states by itself, whereas A2's router only compares two adjacent encoder states through a cosine, so placing a boundary at a landmark requires the encoder states themselves to change there. A1's more accurate boundaries therefore need not shape its representation. After continued pretraining, A2 and A1, whose boundaries are supervised, transfer best and C worst (mean pressure $R^2$ .204 for A2, .200 for A1, .192 for B and .147 for C; Table~\ref{tab:probe-arms}); before continued pretraining, A1 falls slightly below B (.165 against .167). A1 also differs from A2 in two ways at once, a centered kernel of 15
tokens that lets the decision see $\pm350$\,ms and a per-token cross-entropy in place
of a ranking loss, so its boundary accuracy is an upper reference rather than a measurement of
what a causal router costs.

\begin{table}[tb]
\centering\scriptsize\setlength{\tabcolsep}{4pt}
\caption{Reconstruction, representation geometry and boundary accuracy before and after continued pretraining, over 600 held-out MC-MED windows. Entries are medians, before
$\rightarrow$ after. The K0 and K1 columns give boundary accuracy, the F1 of the boundaries against detected landmarks minus the F1 of a rate-matched grid, defined in App.~\ref{app:ace-setup}. The last column is A2's raw sub-beat F1 when a boundary must fall on the landmark's own token, with a grid matched to A2's boundary rate for reference; App.~\ref{app:ace-boundary} also gives the F1 when a match is required within 50\,ms.}
\label{tab:anchoring}
\begin{tabular}{l cc ccc c}
\toprule
& & & & \multicolumn{3}{c}{boundary F1 against landmarks} \\
\cmidrule(lr){5-7}
& recon.\ MSE & eff.\ dim & adj.\ cos & K0, minus grid & K1, minus grid & K0, same token \\
& before\,$\rightarrow$\,after & before\,$\rightarrow$\,after & before\,$\rightarrow$\,after & before\,$\rightarrow$\,after & before\,$\rightarrow$\,after & before\,$\rightarrow$\,after \\
\midrule
\emph{A1}, convolutional router & .0027\,$\rightarrow$\,.0054 & 49.6\,$\rightarrow$\,18.2 & .175\,$\rightarrow$\,.413 & $+$.201\,$\rightarrow$\,$+$.241 & $+$.646\,$\rightarrow$\,$+$.675 & -- \\
\ours \emph{\textbf{A2}}, pairwise router & \best{.0144\,$\rightarrow$\,.0049} & 52.0\,$\rightarrow$\,\best{24.1} & .195\,$\rightarrow$\,\best{.356} & $+$.085\,$\rightarrow$\,$+$.019 & $+$.583\,$\rightarrow$\,$+$.626 & .824\,$\rightarrow$\,.814 \\
\emph{B}, unsupervised placement & .0023\,$\rightarrow$\,.0067 & 56.1\,$\rightarrow$\,19.8 & .170\,$\rightarrow$\,.421 & $-$.125\,$\rightarrow$\,$-$.162 & $+$.480\,$\rightarrow$\,$+$.219 & -- \\
\emph{C}, fixed stride & .0007\,$\rightarrow$\,.0106 & \phantom{0}9.9\,$\rightarrow$\,\phantom{0}5.8 & .699\,$\rightarrow$\,.231 & $+$.003\,$\rightarrow$\,$+$.003 & $-$.001\,$\rightarrow$\,$-$.001 & -- \\
\emph{Grid}, rate-matched to A2 & -- & -- & -- & -- & -- & .180\,$\rightarrow$\,.193 \\
\bottomrule
\end{tabular}
\end{table}

The segmentations and trajectories these medians summarise are drawn window by
window in App.~\ref{app:qualitative}.

\subsubsection*{Changes in representation geometry}\label{app:ace-geometry}

\begin{figure}[tb]
\centering
\includegraphics{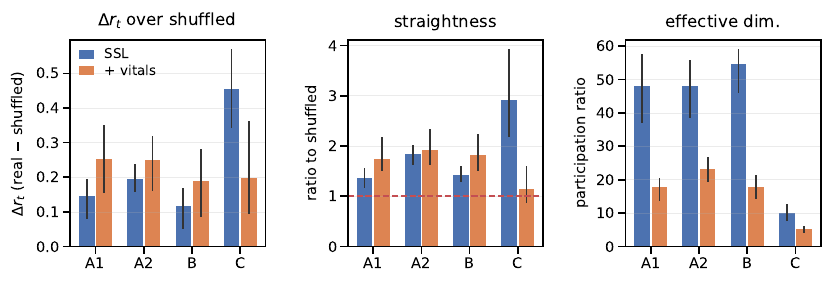}
\caption{Beat-embedding trajectory statistics before and after continued pretraining over
64 MC-MED encounters. \textbf{Left:} $\Delta r_t$, the correlation between embedding distance and time separation on the 15-beat smoothed trajectory, minus the same correlation with the window's beats shuffled. \protect\textbf{Centre:} straightness of the smoothed trajectory, the distance between its ends over its length, divided by that of the shuffled window; the dashed line is a ratio of one.
\textbf{Right:} effective dimensionality as the participation ratio. Bars are medians and
whiskers inter-quartile ranges.}
\label{fig:traj-stats}
\end{figure}

\textbf{Continued pretraining compresses the representation and strengthens its slow
component.} From one beat to the next the beat embeddings show no measured order. The cosine between
successive displacement vectors is $-.49$ in A1, A2 and B, the
value a sequence of independent points gives, which is consistent with independence at
that scale without establishing it. Averaged over fifteen beats a slow component does appear, but a moving
average manufactures one from independent points on its own, so we report the excess over a within-window shuffle of the beat order. That excess rises in A1, A2 and B, $\Delta r_t$ from $+.145$ to $+.252$ in A1, $+.195$ to $+.250$ in A2 and
$+.116$ to $+.189$ in B, straightness, the distance between the ends of the smoothed trajectory divided by its length and taken relative to the shuffled window, rises with it, and
effective dimension halves over the same windows, $48.1$ to $23.3$ in A2 and falls
further in the other two (Figure~\ref{fig:traj-stats}; Table~\ref{tab:anchoring} reports
the same quantity on the windows of the boundary analysis). Both $\Delta r_t$ and straightness are measured against the same window with its beats shuffled, which removes order of any kind. It does not separate a slow component that carries state from one that drifts with
elapsed time, and no analysis here makes that separation.

What the compression leaves can still be read out linearly. On the Stanford wearable AF cohort (App.~\ref{app:baselines}) a linear probe holds a three-class signal-quality macro-F1 of $.78$ to $.80$ before and after continued pretraining, unchanged within its spread. The same probe detects atrial fibrillation with $.53$ to $.58$ AUROC both before and after, so on that cohort this probe is not a
sensitive test of whether continued pretraining changes rhythm-related information. It is
also a different recording from the ones above, wrist photoplethysmography resampled
from 32\,Hz and probed on segment-averaged embeddings rather than per-beat embeddings, and the two
should not be treated as one experiment.

\clearpage
\subsection{Qualitative examples before and after continued pretraining}\label{app:qualitative}

The pages below draw, window by window, what App.~\ref{app:anchoring-effect} reports as medians over hundreds of windows. They are illustrations of quantities reported there and make no claim of their own.

\subsubsection*{Qualitative visualization of beat representations}\label{app:qual-traj}

\begin{sidewaysfigure}[p]
\centering
\includegraphics{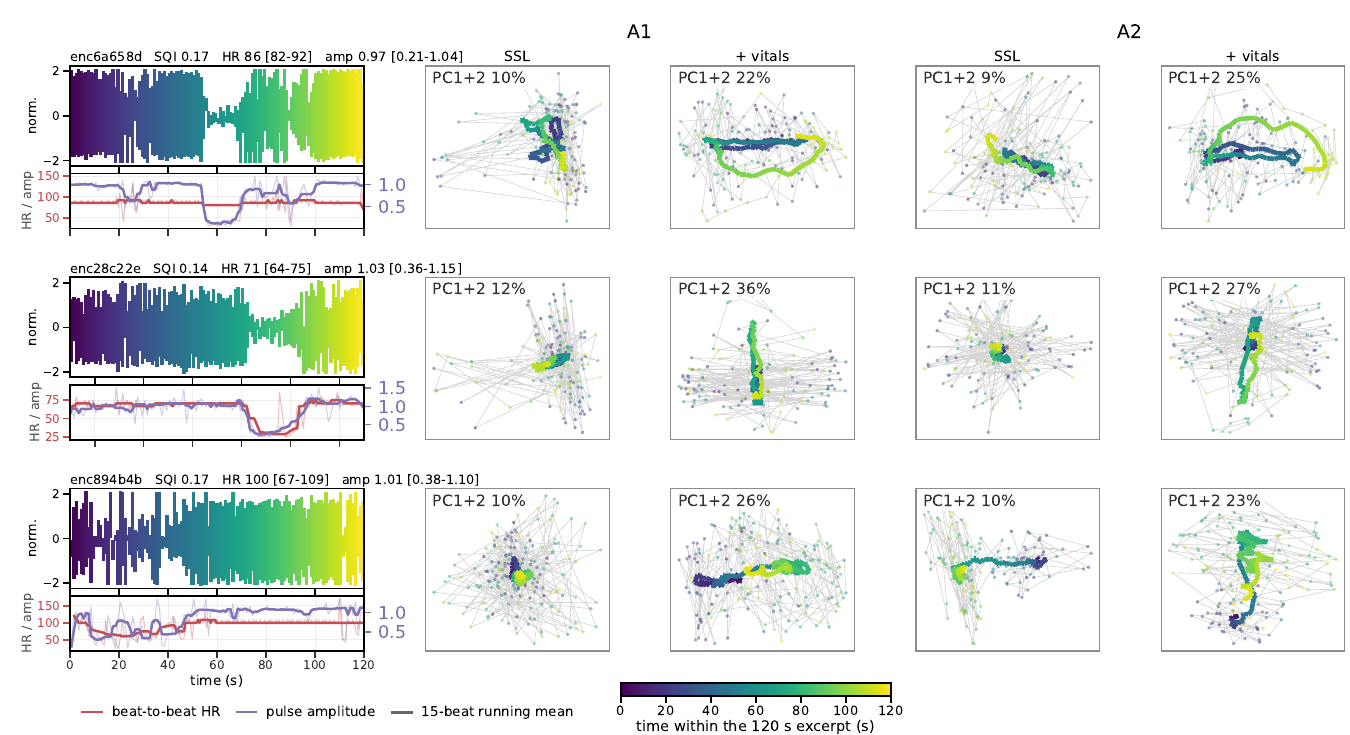}
\caption{Beat-embedding trajectories of A1 and A2, before and after continued pretraining, in three MC-MED encounters. The two columns within a variant are that variant after self-supervised pretraining and after continued pretraining. \textbf{Left:} the input
over the same span, a per-second envelope above and the detector's beat-to-beat heart rate and
pulse amplitude below, drawn on the same time axis for reference. \textbf{Right:} dots and
grey lines are the beats and their order and the heavy coloured curve is the 15-beat smoothed
trajectory, with colour running over the 120\,s excerpt. The principal components are fitted
separately in each panel, so PC1+2 is that panel's own explained variance and no panel is
comparable with another by the direction, size or shape of its path. Rows are drawn in order
of how far the pulse amplitude moves.}
\label{fig:traj-grid-a}
\end{sidewaysfigure}

\begin{sidewaysfigure}[p]
\centering
\includegraphics{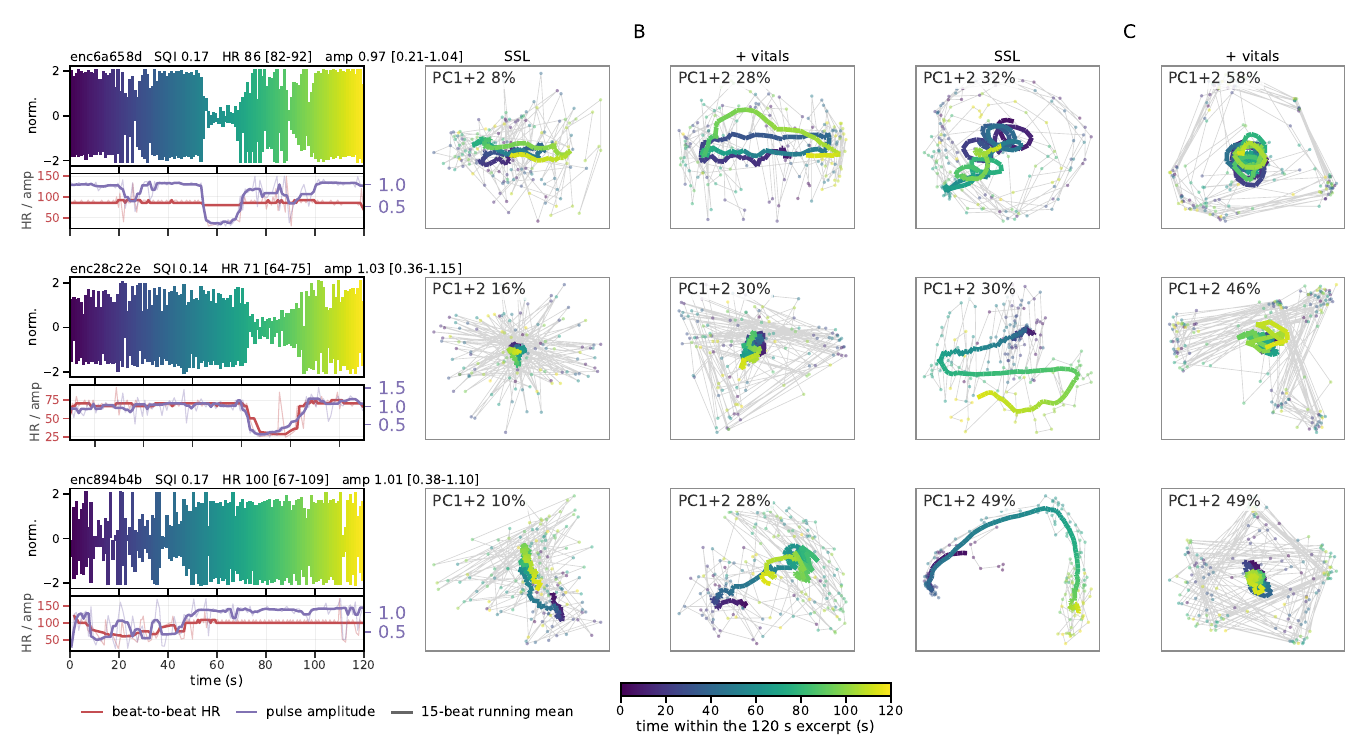}
\caption{Beat-embedding trajectories of B and C, before and after continued pretraining. Encounters, input traces, projection
and conventions are those of Figure~\ref{fig:traj-grid-a}.}
\label{fig:traj-grid-b}
\end{sidewaysfigure}

\begin{sidewaysfigure}[p]
\centering
\includegraphics{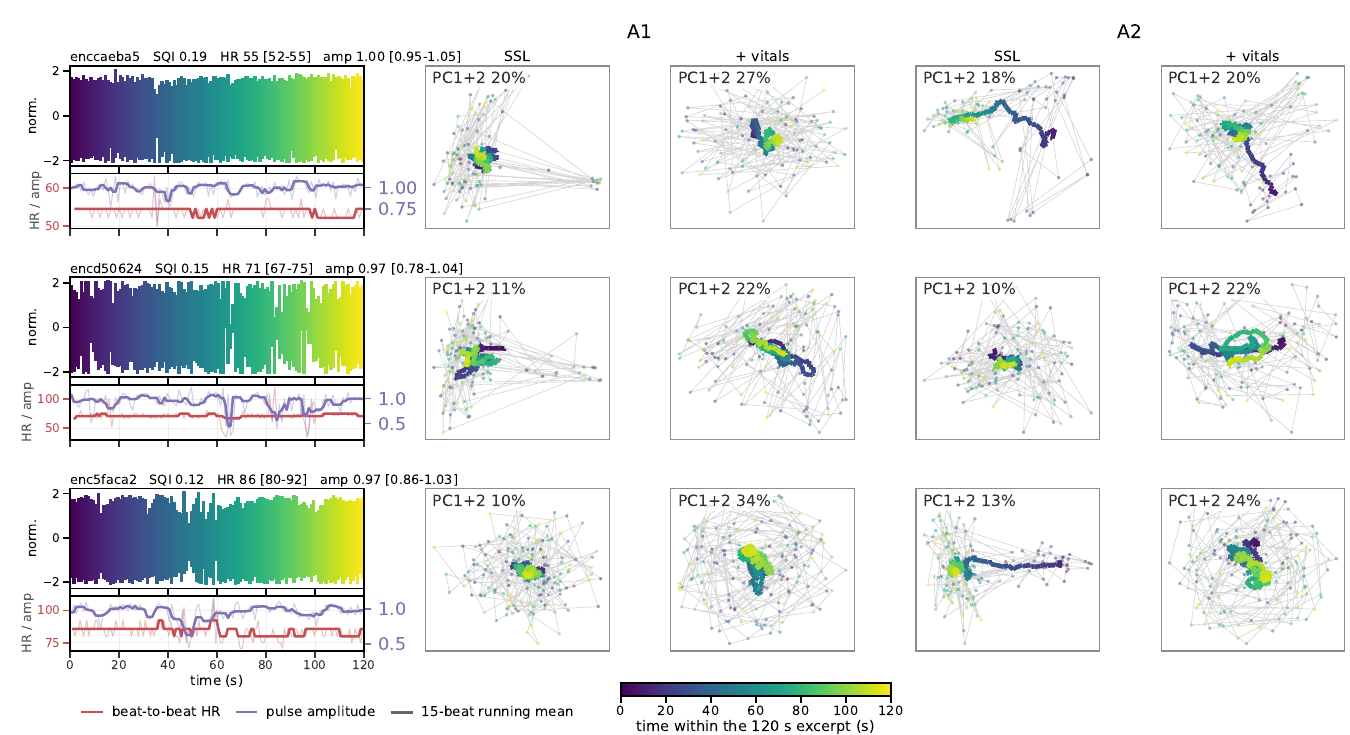}
\caption{Beat-embedding trajectories of A1 and A2 in three further MC-MED
encounters, drawn as in Figure~\ref{fig:traj-grid-a} but with rows spread evenly over charted
heart rate rather than ordered by amplitude movement.}
\label{fig:traj-grid-hr-a}
\end{sidewaysfigure}

\begin{sidewaysfigure}[p]
\centering
\includegraphics{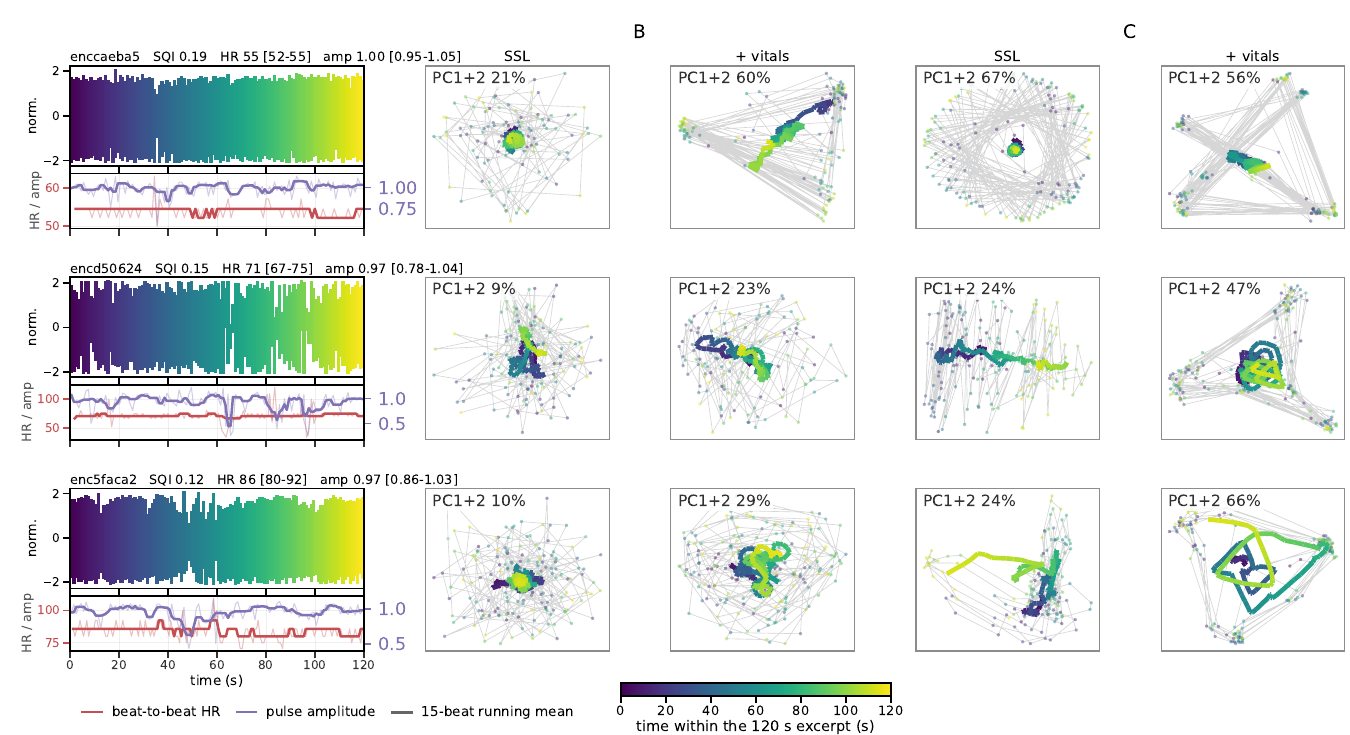}
\caption{Beat-embedding trajectories of B and C in the encounters of
Figure~\ref{fig:traj-grid-hr-a}, drawn as in Figure~\ref{fig:traj-grid-a}.}
\label{fig:traj-grid-hr-b}
\end{sidewaysfigure}

Four pages, Figures~\ref{fig:traj-grid-a} to~\ref{fig:traj-grid-hr-b}, draw the same
recording excerpts as each variant represents them before and after continued pretraining, two variants to a page. Dots are beat embeddings and the grey line joining them their order in
time, colour runs over the excerpt, and the heavy curve is a 15-beat moving average over
the embeddings. The heart rate and pulse amplitude beside each excerpt are the detector's,
drawn on the same time axis for reference. The principal components are fitted separately
in each panel, so the directions of the axes and the size and shape of a path belong to
that panel alone and are not comparable between variants or between stages.

Rows are drawn under two rules, one ordering encounters by how far the pulse amplitude
moves within a window and one spreading them evenly over charted heart rate, in both cases
among the encounters whose SQI (App.~\ref{app:fiducials}) is at least $0.10$. The two schemes give
complementary views of variation in pulse amplitude and in heart rate.

\subsubsection*{Boundary placement and waveform reconstruction}\label{app:qual-wave}

\begin{figure}[p]
\centering
\includegraphics[width=\linewidth]{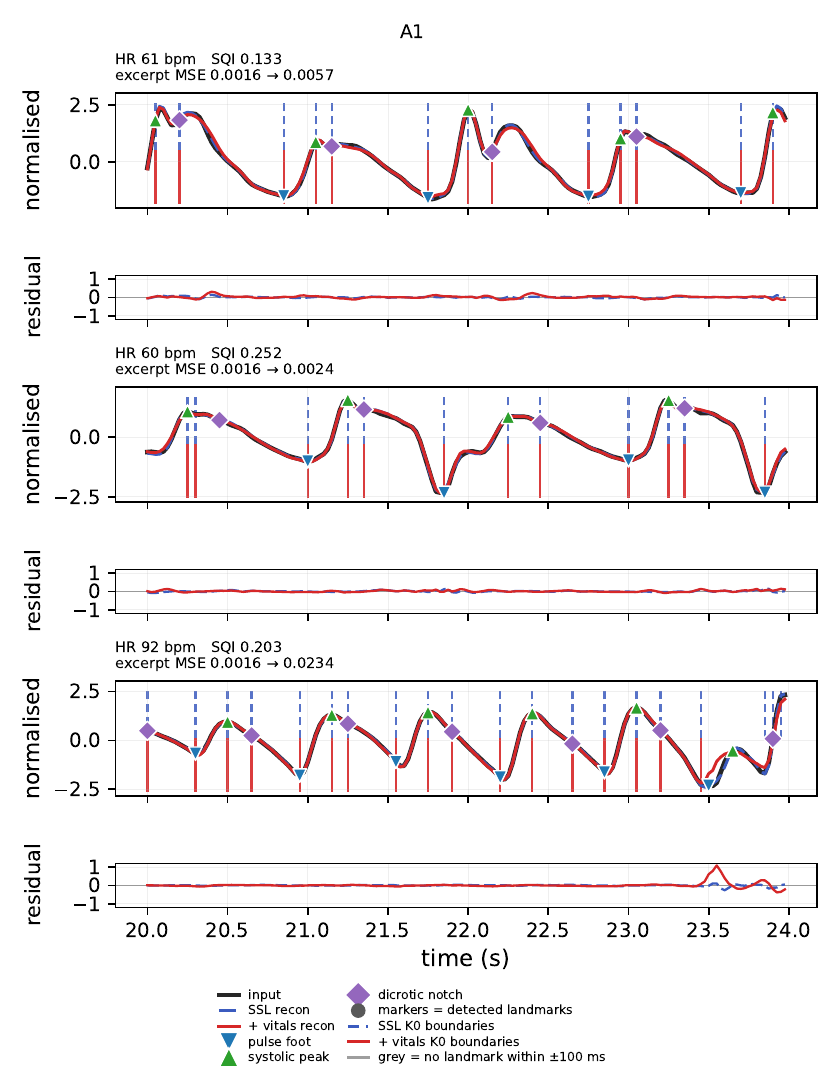}
\caption{Waveform reconstruction and sub-beat boundaries of A1 in three MC-MED excerpts. Black
is the input and dashed blue and solid red the reconstruction before and after continued pretraining, overlap-added from the decoder's per-token 0.5\,s outputs. Markers on the
trace are the detector's pulse feet, systolic peaks and dicrotic notches. Vertical lines are
K0 boundaries, dashed above the axis before continued pretraining and solid below it after, offset so
that coincident boundaries stay visible and grey where no landmark falls within
$\pm100$\,ms. The narrow panel under each excerpt is the reconstruction residual on a scale
shared by every row.}
\label{fig:wave-a1}
\end{figure}

\begin{figure}[p]
\centering
\includegraphics[width=\linewidth]{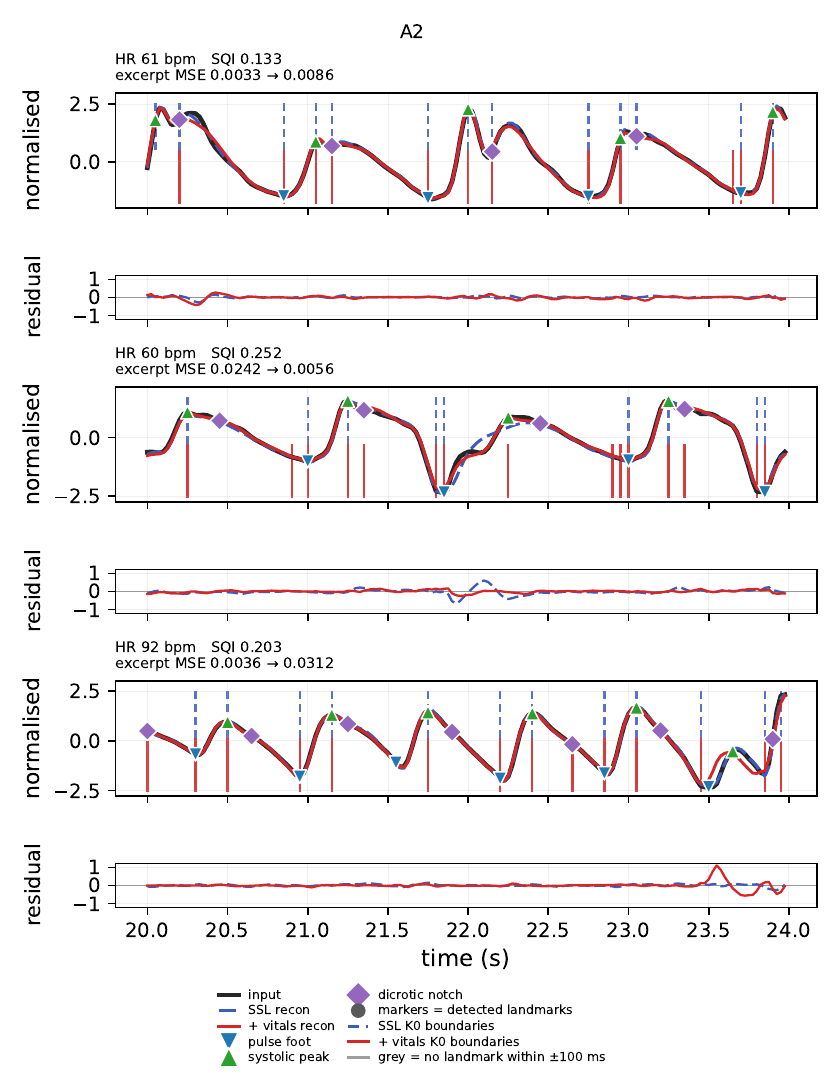}
\caption{Waveform reconstruction and sub-beat boundaries of A2, in
the conventions of Figure~\ref{fig:wave-a1}.}
\label{fig:wave-a2}
\end{figure}

\begin{figure}[p]
\centering
\includegraphics[width=\linewidth]{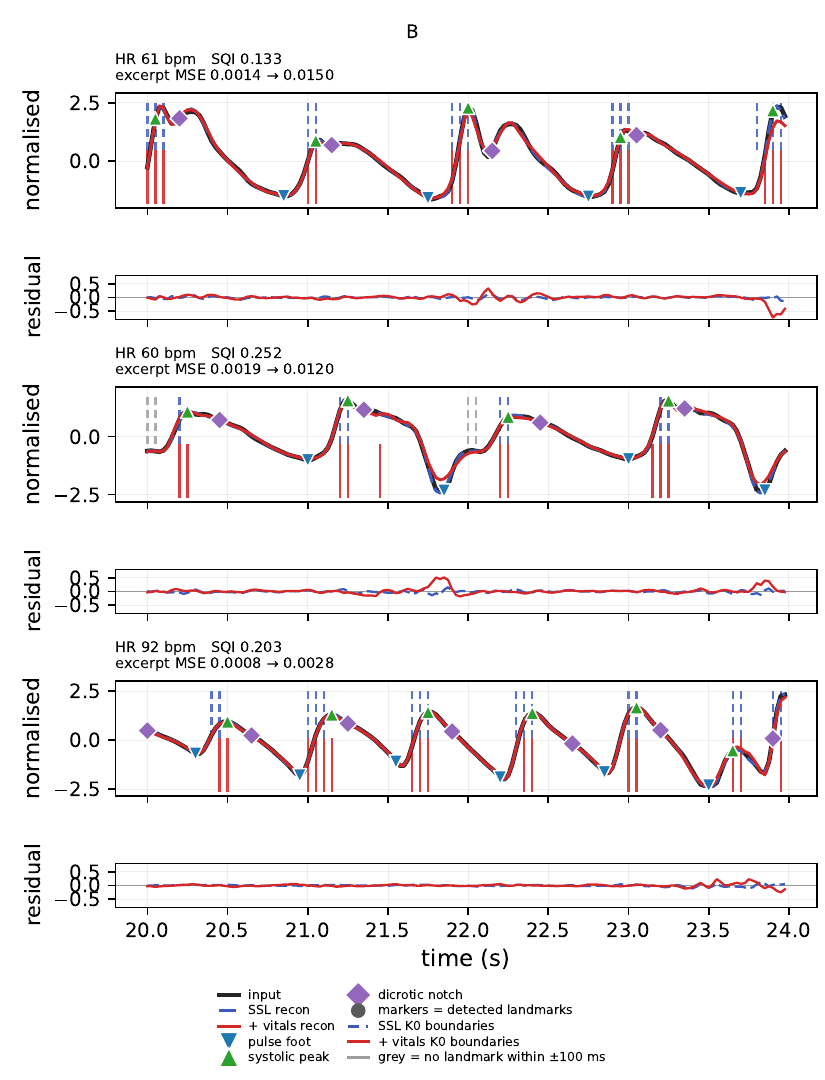}
\caption{Waveform reconstruction and sub-beat boundaries of B, in the conventions of Figure~\ref{fig:wave-a1}.}
\label{fig:wave-b}
\end{figure}

\begin{figure}[p]
\centering
\includegraphics[width=\linewidth]{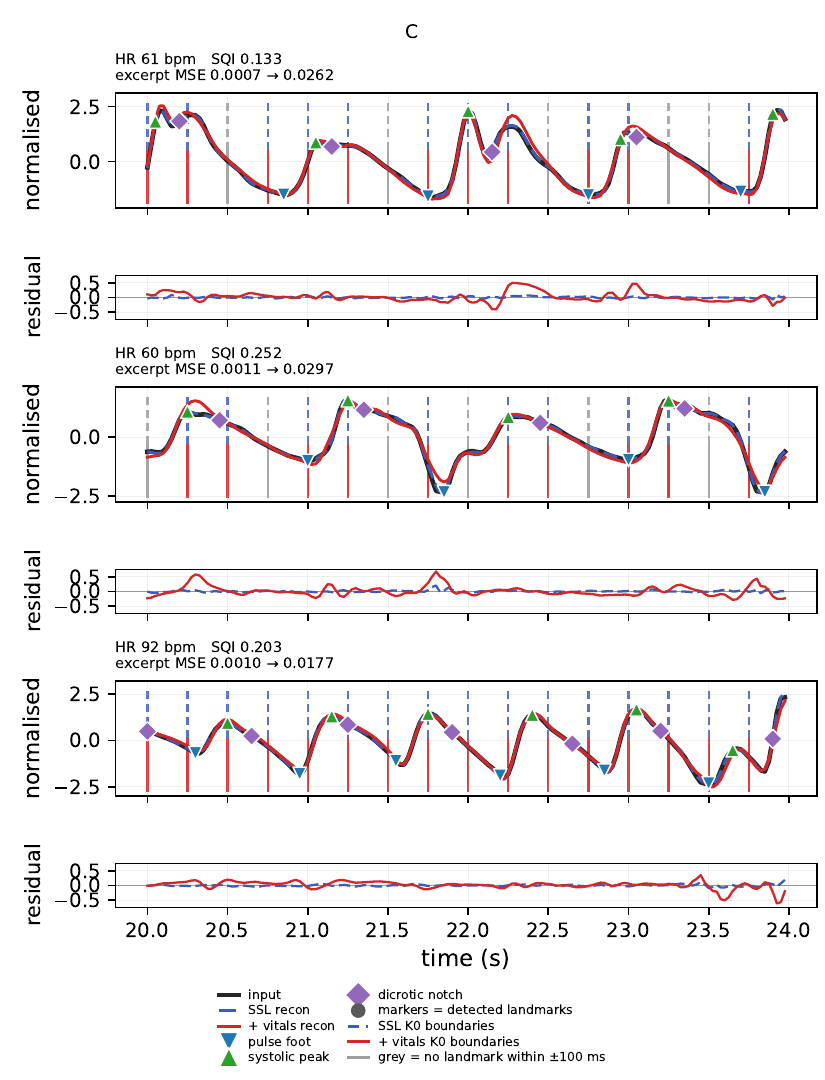}
\caption{Waveform reconstruction and fixed-stride sub-beat boundaries of C, in the conventions of
Figure~\ref{fig:wave-a1}.}
\label{fig:wave-c}
\end{figure}

\textbf{What the segmentations look like.} Figures~\ref{fig:wave-a1}
to~\ref{fig:wave-c} draw three windows per variant on the same cohort, sampled across
heart-rate and signal-quality ranges from the 21 of 66 encounters whose SQI is at least $0.10$; the sampling uses the SQI alone and no model output. Each panel carries the input, the two reconstructions and
the two sets of K0 boundaries, with the detector's landmarks marked on the trace; the
reconstruction is the overlap-add average of the decoder's per-token 0.5\,s outputs, since
every sample is predicted ten times and the average is the model's claim. A1 places
one boundary of each landmark class per cycle. A2 covers the classes with the dicrotic
notch intermittent. B carries no boundary at the dicrotic notch at all and spends two
or three on the systolic peak instead, which is the shape a rate that is met while a
class is missed takes. C is an even grid, unrelated to the trace, and its
reconstruction overshoots the systolic peak and flattens the notch.

\end{document}